\RequirePackage{xcolor}
\documentclass{article}

\usepackage{arxiv}

\usepackage[utf8]{inputenc} 
\usepackage[T1]{fontenc}    
\usepackage{url}            
\usepackage{booktabs}       
\usepackage{amsfonts}       
\usepackage{nicefrac}       
\usepackage{microtype}      
\usepackage{graphicx}
\usepackage{placeins} 
\usepackage[numbers,sort]{natbib}
\usepackage{amsmath}
\usepackage{amssymb}
\usepackage{mathtools}
\usepackage{amsthm}
\usepackage{multirow}
\usepackage{comment}
\usepackage{wrapfig}
\usepackage{xspace}
\usepackage{tikz}
\usetikzlibrary{plotmarks}
\usepackage{hyperref}       
\usepackage{doi}

\newcommand{\Rval}{\mathcal{R}^{\mathrm{val}}}

\newcommand{\Rtarget}{\mathcal{R}_{\mathrm{target}}}
\newcommand{\Dval}{\mathcal{D}_r^{\mathrm{val}}}

\makeatletter
\DeclareRobustCommand\bmvaOneDot{\futurelet\@let@token\bmv@onedotaux}
\def\bmv@onedotaux{\ifx\@let@token.\else.\null\fi\xspace}
\makeatother
\def\eg{\emph{e.g}\bmvaOneDot}

\def\etal{\emph{et al}\bmvaOneDot}

\title{SCULPT: Selective Consensus Unlearning via Layer-Scaled Pooled Task-Vectors for Trustworthy Vision Transformers}

\author{
	Martinus Grady Naftali\textsuperscript{1} \qquad
	Rajshree Rai\textsuperscript{1} \qquad
	Duy Cao\textsuperscript{1} \qquad
	Bogdan Iancu\textsuperscript{1,3} \qquad
	Natalia D\'{i}az-Rodr\'{i}guez\textsuperscript{2} \\[1ex]
	\textsuperscript{1}\AA bo Akademi University \qquad
	\textsuperscript{2}Universidad de Granada \qquad
	\textsuperscript{3}Novia University of Applied Sciences \\[1ex]
	\texttt{grady.naftali@abo.fi}, \texttt{rajshree.rai@abo.fi}, \texttt{thanhduy.cao@abo.fi}, \\
	\texttt{bogdan.iancu@abo.fi}, \texttt{nataliadiaz@ugr.es}
}

\renewcommand{\shorttitle}{SCULPT: Selective Consensus Unlearning}

\hypersetup{
pdftitle={SCULPT: Selective Consensus Unlearning via Layer-Scaled Pooled Task-Vectors for Trustworthy Vision Transformers},
pdfauthor={Martinus Grady Naftali, Rajshree Rai, Duy Cao, Bogdan Iancu, Natalia D\'{i}az-Rodr\'{i}guez},
}

\begin{document}

\maketitle

\begin{abstract}
Vision foundation models trained on web-scale corpora can internalize sensitive, proprietary, or potentially hazardous visual concepts. After deployment, suppressing such concepts through full retraining is often computationally prohibitive. Prior work proposes negating fine-tuned task vectors in parameter space, providing a gradient-free editing step given fine-tuned checkpoints. Existing sign-consensus methods estimate task vectors from multiple fine-tuned models obtained under different hyperparameter settings, retain only the vector components that exhibit consistent signs across models, and then perform unlearning by subtracting the aggregated vector from the original model. Although effective, this consensus rule is overly restrictive: if any contributing model disagrees in sign on a coordinate, that coordinate is discarded from the merged vector. To address this limitation, we introduce \textbf{SCULPT} (\textbf{S}elective \textbf{C}onsensus \textbf{U}nlearning via \textbf{L}ayer-scaled \textbf{P}ooled \textbf{T}ask-vectors), a post-hoc framework for domain-level visual concept unlearning that reuses checkpoint pools from fine-tuning sweeps. SCULPT first applies a per-coordinate signal-to-deviation gate that filters updates relative to trajectory dispersion and prunes low-signal updates from the active voter pool. It then enforces sign consensus among the remaining checkpoints and rescales layer groups of the merged task vector by inverse-norm factors, balancing updates across depth. Across three backbone model sizes and eight datasets, SCULPT yields improved forgetting accuracy relative to several baseline unlearning methods while maintaining competitive ImageNet retention. Locked-parameter ablations show that removing directional filtering degrades performance on certain tasks, while removing layer-wise scaling produces different task-dependent failures. These findings support a modular framework in which consensus filtering and layer scaling are selected per task. Code available at: \url{https://github.com/mgradyn/SCULPT}.
\end{abstract}

\section{Introduction}
\label{sec:intro}

Vision foundation models (e.g.\ CLIP~\cite{radford2021clip}) have become the cornerstone of today's computer vision. However, because they rely on ever-increasing amounts of data for training, including vast web-scale datasets, they can acquire private, proprietary, or policy-violating visual concepts. Legal and deployment concerns, including the GDPR ``Right to Erasure''~\cite{hoofnagle2019gdpr} and post-deployment risk-governance provisions in the EU AI Act~\cite{euaiact2024}, motivate mechanisms for suppressing unwanted concepts in deployed models. Strong reliability matters because external safety filters can be bypassed~\cite{rando2022redteaming}. This motivates suppressing the offending capabilities through interventions in model weights while preserving the rest of the model's visual utility~\cite{ilharco2023taskarithmetic,kim2024negmerge}. Here, we study \emph{domain-level} unlearning: each forget task comprises an entire visual domain, such as traffic signs or vehicle models. Our experiments evaluate classification suppression rather than instance-level deletion or complete representational removal.

Retraining the entire multimodal foundation model from scratch on a filtered web-scale corpus to suppress a single visual concept is computationally prohibitive, while downstream fine-tuning does not guarantee that previously acquired capabilities become inaccessible. Machine unlearning offers an alternative by directly modifying deployed weights~\cite{bourtoule2021machine,golatkar2020eternal,thudi2022unrolling,jia2023model,fan2024salun}. Task Arithmetic~\cite{ilharco2023taskarithmetic} provides a simple editing strategy that is gradient-free once fine-tuned checkpoints are available: fine-tuning pretrained weights $\theta_0$ on a forget set $\mathcal{D}_f$ yields a task vector $\tau=\theta_{\text{ft}}-\theta_0$, which is then subtracted from the base model ($\theta_{\text{unlearn}}=\theta_0-\alpha\tau$) to suppress target-task performance.
\begin{figure*}[t]
\centering
\includegraphics[width=\textwidth]{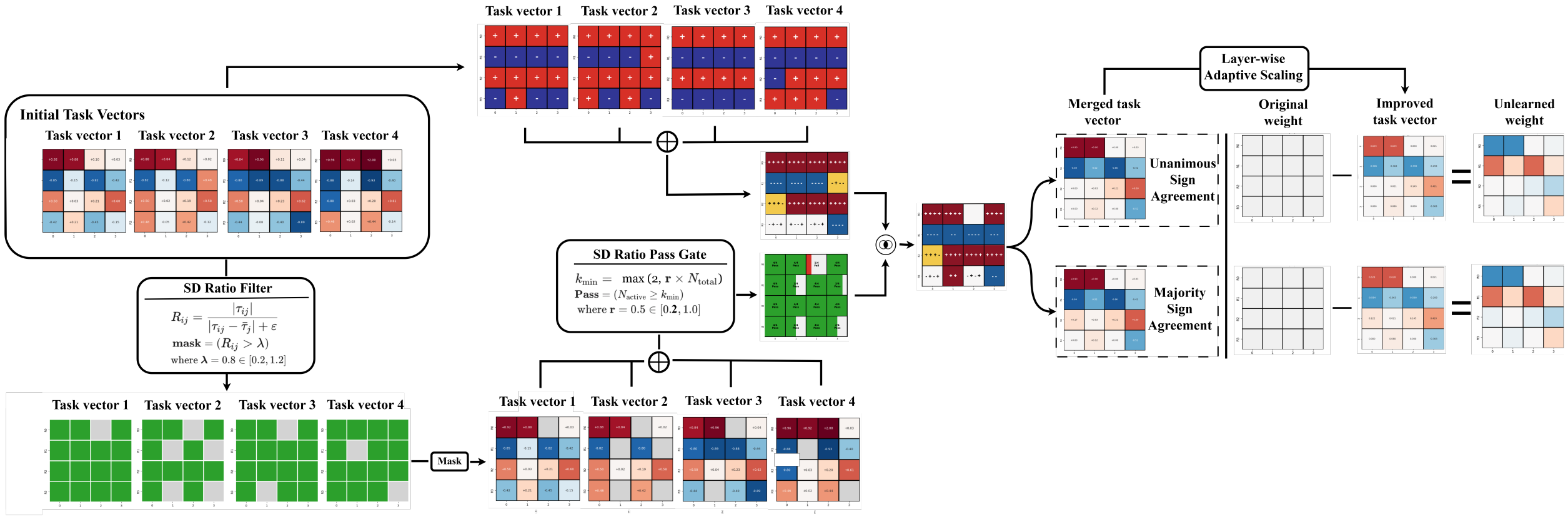}
\caption{SCULPT for domain-level visual concept unlearning. (1)~Extract task vectors $\tau_i=\theta_i-\theta_0$ from a fine-tuned checkpoint pool and compute mean $\bar{\tau}$. (2)~Filter updates by their signal-to-deviation ratio $R_{ij}>\lambda$. (3)~Apply sign consensus over active voters. (4)~Modulate layer groups by inverse norms $\gamma_l=(\|\tau_l^*\|_2+\varepsilon)^{-\beta}$. (5)~Select the configuration and strength using the calibration constraint $\Rval(\hat{\theta})\ge0.95\Rval(\theta_0)$.}
\label{fig:overview}
\end{figure*}

In practice, direct task-vector negation is limited by task-dependent variation in parameter updates. For diffuse, multi-attribute concepts, such as vehicle models in Cars or surface textures in DTD, agreement across runs helps avoid damaging shared features. For tasks such as traffic signs in GTSRB and satellite land covers in EuroSAT, depth scaling provides an additional control over inter-block norm differences on ViT-B/16 and ViT-L/14. These observations motivate three specific modes of parameter-space degradation.

For diffuse concepts with wide intra-class variance, different fine-tuning runs can yield conflicting directions. Negating unaligned updates can introduce off-target perturbations that degrade retain performance~\cite{kim2024negmerge}. In the ViT-B/16 ablation, removing consensus causes \textbf{catastrophic collateral} damage, reducing ImageNet retain accuracy to 16.6\% on Cars and 18.5\% on DTD, despite low forget accuracy.

Layer heterogeneity~\cite{wang2026larv} motivates adaptive scaling to address possible \textbf{depth-wise residual representations}. A global coefficient applies larger weight changes to high-norm task-vector groups. Without adaptive scaling, the edit can suppress target performance less effectively. In the ViT-B/16 ablation, forget accuracy worsens from 6.8\% to 10.9\% on EuroSAT and from 15.9\% to 25.2\% on RESISC45 when scaling is removed.

Trajectory variation, potentially including \textbf{optimizer noise}, can induce sign discordance and cause \textbf{coordinate starvation} when unanimous voting rejects potentially useful editing coordinates. For MNIST on ViT-B/16, omitting ratio filtering before voting raises forget accuracy from 5.4\% to 25.2\%. This motivates constructing an active voter pool before applying the sign rule.

We address these limitations with \textbf{SCULPT} (\textbf{S}elective \textbf{C}onsensus \textbf{U}nlearning via \textbf{L}ayer-scaled \textbf{P}ooled \textbf{T}ask-vectors), a framework that treats concept unlearning as structured signal extraction (Figure~\ref{fig:overview}). 
To this end, SCULPT applies a signal-to-deviation gate to select parameter updates relative to checkpoint dispersion. It uses sign voting to filter conflicting trajectories and inverse-norm scaling to balance update magnitudes across layer groups.

We validate SCULPT across three CLIP Vision Transformer scales (ViT-B/32, ViT-B/16, ViT-L/14) on eight benchmark datasets spanning traffic sign recognition (GTSRB), satellite and aerial remote sensing scene classification (EuroSAT, RESISC45), fine-grained vehicle classification (Cars), digit recognition (SVHN, MNIST), describable texture classification (DTD), and scene recognition (SUN397). Across these evaluations, SCULPT identifies operating points that substantially suppress target-domain accuracy under the operational 95\% retention calibration constraint ($\Rval(\hat{\theta})\ge0.95\Rval(\theta_0)$), following NegMerge~\cite{kim2024negmerge} and the earlier Task Arithmetic protocol~\cite{ilharco2023taskarithmetic}, while maintaining competitive ImageNet retention across benchmarks. Calibration and reported test retention use disjoint splits.

\textbf{Contributions.} Our core contributions are:
\begin{enumerate}
\item \textbf{Mechanistic Synthesis for Targeted Unlearning:} We identify three limitations of task-vector negation (magnitude deviations, contradictory directionality, and depth-wise norm imbalance) and address them with three complementary modules: a signal-to-deviation gate, sign-consensus voting over an active voter set, and inverse-norm layer scaling. Locked-parameter ablations show that each module addresses a failure mode on a different subset of tasks at the selected configurations.
\item \textbf{Modular Search Under Operational Retention Constraints:} Adopting the 95\% retention calibration constraint from NegMerge~\cite{kim2024negmerge}, following Task Arithmetic~\cite{ilharco2023taskarithmetic} ($\Rval(\hat{\theta})\ge0.95\Rval(\theta_0)$), we formulate a modular unlearning framework and a two-phase hyperparameter search that identifies validation-selected operating points while controlling capability loss.
\item \textbf{Uncovering the Forget-Only Optimization Trap:} Through systematic ablations, accompanied by qualitative Grad-CAM maps, we show how forget-only metrics can reward severe utility degradation, and how consensus and depth scaling address complementary failures.
\item \textbf{Multi-Domain Verification:} Across 24 evaluations covering 3 ViT scales and 8 visual classification tasks, SCULPT achieves lower forget-set accuracy than every listed merging baseline in 20 of 24 architecture-dataset configurations while maintaining competitive ImageNet retention.
\end{enumerate}
\section{Related Work}
\label{sec:relwork}

\subsection{Visual Concept Erasure and Machine Unlearning}

Early machine unlearning studies use partitioned retraining~\cite{bourtoule2021machine} and parameter scrubbing with influence functions and Fisher-based approximations~\cite{golatkar2020eternal,golatkar2020forgetting}. Recent works examine optimization unrolling~\cite{thudi2022unrolling}, parameter sparsification~\cite{jia2023model}, zero-shot unlearning~\cite{chundawat2023zeroshot}, and gradient saliency~\cite{fan2024salun}. Generative concept-erasure methods suppress prompt-associated generation~\cite{kumari2023ablating,gandikota2024unified,gandikota2023erasing}; our experiments instead evaluate classification suppression. LoTUS~\cite{spartalis2025lotus} introduces a retrain-free metric alongside an unlearning method for settings where full retraining is impractical.

Beyond weight arithmetic, Boundary Unlearning~\cite{chen2023boundary} adjusts decision boundaries using a shadow class. Information-theoretic unlearning~\cite{foster2024jit} connects sample influence to information gain. SALSA~\cite{makroo2025salsa} redistributes predicted class probabilities on forget data while anchoring parameters near initialization. Selective Synaptic Dampening (SSD)~\cite{foster2024fast} uses Fisher-information statistics to dampen parameters.

Unlearning methods differ in gradient and parameter-statistic requirements~\cite{cho2024vitmul,foster2024fast}. CLIP approaches include SLUG~\cite{cai2025slug}, synthetic-sample unlearning~\cite{kravets2025zeroshot}, subgroup forgetting~\cite{zhang2025targeted}, CLIPErase~\cite{yang2025cliperase}, and DIET~\cite{kunananthaseelan2026diet}. SCULPT derives an editing vector from available fine-tuned checkpoints, then edits the pretrained model without gradients or retain-set training. Selection uses forward forget/retain validation. Appendix~\ref{app:operating_assumptions} compares requirements and published results (Tables~\ref{tab:operating_assumptions}--\ref{tab:published_clip_unlearning}).

\subsection{Weight Arithmetic and Parameter Merging}
Task Arithmetic~\cite{ilharco2023taskarithmetic} shows that linear operations in parameter space can steer model capabilities. Model Soups~\cite{wortsman2022model} shows that averaging fine-tuned checkpoints can improve accuracy without increasing inference cost or requiring permutation alignment. Models trained from different random initializations can occupy permutation-equivalent solutions~\cite{entezari2022role,ainsworth2023git}; fine-tuning from a shared pretrained model instead provides a common parameter coordinate system. Prior studies report low-loss connectivity between fine-tuned solutions under suitable conditions~\cite{neyshabur2020transfer,wortsman2022model}. In multi-task parameter fusion, TIES-Merging~\cite{yadav2024ties} resolves sign conflicts via coordinate trimming, MagMax~\cite{marczak2024magmax} applies maximum-magnitude retention, and ZipIt!~\cite{stoica2023zipit} aligns features across disparate representations.

SCULPT adapts weight arithmetic to unlearning. TALL-masks~\cite{wang2024tall} uses an \emph{inter-task} mask ($|\tau_t| \ge |\tau_{\text{MTL}} - \tau_t| \cdot \lambda_t$) to resolve cross-dataset interference. SCULPT operates on checkpoints of the \emph{same} dataset, using an \emph{intra-task} signal-to-deviation filter ($R_{ij}$) based on checkpoint dispersion. NegMerge~\cite{kim2024negmerge} enforces sign unanimity across raw task vectors, which can zero a coordinate when one checkpoint disagrees. SCULPT instead votes over active checkpoints, searches an agreement ratio $r \in [0.2, 1.0]$, and relaxes the voter threshold when mask density falls below a target $\delta_{\min}=0.05$. Training-time approaches include Jacobian-based linearization~\cite{ortiz2023task}. TaLoS~\cite{iurada2025efficient} is a sparse fine-tuning method that promotes near-linearity without explicit network linearization; task negation uses its specially constructed vectors, unlike SCULPT's available pool. FDA~\cite{shi2025fda} optimizes input-space anchors for merging. Post-hoc consensus can also be applied to linearized task vectors~\cite{kim2024negmerge}; this compatibility does not establish a numerical comparison under matched training and tuning budgets.

\subsection{Transformer Representation Heterogeneity}

Representations within deep neural networks vary systematically with network depth~\cite{yosinski2014transferable}. Transfer studies distinguish more generic early-layer features from features that become increasingly task-specific in later layers. Similarity studies utilizing CKA~\cite{kornblith2019similarity} and CCA~\cite{morcos2018insights} further characterize how representations differ across layers, architectures, and training conditions. These findings motivate treating layer contributions differently rather than assuming a uniform response to parameter perturbations. For Vision Transformer model merging, Wang \etal~\cite{wang2026larv} introduce Layer-wise Adaptive Rescaling Veneer (LARV), showing the value of layer-dependent scaling to suppress shallow-layer interference while preserving deeper task-specific alignment.

In concept unlearning, these observations motivate balancing the weight changes applied across depth. A global coefficient scales every block equally in relative terms, leaving blocks with large task-vector norms to contribute larger absolute perturbations. SCULPT provides an inverse-norm control over this imbalance. Our scaling ablations quantify the resulting classification trade-offs, and Grad-CAM~\cite{selvaraju2017gradcam} supplies complementary qualitative, class-conditioned attribution maps.

\section{Methodology}
\label{sec:method}

\subsection{Problem Formulation and Noise Decomposition}
Let $\theta_0 \in \mathbb{R}^d$ denote the parameters of a pretrained vision foundation model (\eg, a CLIP Vision Transformer), and let $\mathcal{D}_f$ denote an entire forget domain. The objective is to minimize classification accuracy on $\mathcal{D}_f$ while preserving accuracy on benign data $\mathcal{D}_r$. Evaluation uses a fixed CLIP classification head, so the measured change follows an encoder edit rather than a newly trained readout. This measures behavioral suppression; another readout might still recover target information.

Standard task arithmetic unlearning fine-tunes $\theta_0$ on $\mathcal{D}_f$ to obtain a checkpoint $\theta_f$, forming $\tau = \theta_f - \theta_0$. The edit subtracts this vector: $\hat{\theta} = \theta_0 - \alpha \tau$, where $\alpha > 0$ controls strength. Performance varies across fine-tuning choices~\cite{kim2024negmerge}, motivating the use of multiple trajectories rather than assuming a single task vector isolates the target concept.

SCULPT avoids this single-checkpoint dependency by pooling $n\approx30$ fine-tuned checkpoints $\{\theta_i\}_{i=1}^n$, reusing NegMerge's released checkpoint pool~\cite{kim2024negmerge}. As discussed by Model Soups~\cite{wortsman2022model} and NegMerge~\cite{kim2024negmerge}, finding an effective task vector can involve fine-tuning multiple models across hyperparameter sweeps; a single-checkpoint workflow retains one candidate and leaves the others unused. Reusing those checkpoints incurs no additional training overhead when the sweep already exists. Constructing a new pool, however, requires approximately 30 fine-tuning runs. NegMerge studies pools of 10--30 models. SCULPT additionally searches merge settings and editing strengths. All checkpoints $\theta_i$ are fine-tuned from the shared base $\theta_0$, giving task vectors $\tau_i=\theta_i-\theta_0$ a common coordinate system in which element-wise operations are well-defined. Prior work on low-loss connectivity motivates combining fine-tuned solutions~\cite{neyshabur2020transfer,frankle2020linear}, although shared initialization alone does not guarantee a common low-loss basin. The pool exhibits three update characteristics that motivate our modules: (1)~magnitude deviations from trajectory dispersion; (2)~directional sign contradictions; and (3)~depth-dependent norm imbalances across transformer blocks.

\subsection{Stage 1: Task Vector Extraction from Checkpoint Pools}
Let $\{\theta_i\}_{i=1}^n$ be $n$ models fine-tuned on the forget set $\mathcal{D}_f$ from the shared base $\theta_0$. The raw task vector for checkpoint $i$ is $\tau_i = \theta_i - \theta_0$ for $i \in \{1, \dots, n\}$.

\textbf{Preserving Raw Update Magnitudes.} Rather than normalizing task updates, SCULPT preserves raw $L_2$ magnitudes. Update norms retain information about adaptation strength across different fine-tuning configurations, although magnitude alone does not establish the quality of a direction. Normalization would flatten these differences in the aggregate vector and change the SD-ratio denominator. We compute the consensus reference as the element-wise pool mean: $\bar{\tau}=\frac{1}{n}\sum_{i=1}^n\tau_i$.

\subsection{Stage 2: Signal-to-Deviation Ratio Filtering with Sign-Consensus}
\label{subsec:stage2}
To prevent noisy coordinates from degrading the unlearning vector, SCULPT filters candidate parameters through two checks: a Signal-to-Deviation (SD) ratio gate and a sign-consensus voter.

\textbf{Signal-to-Deviation (SD) Ratio Gate.} For checkpoint $i \in \{1, \dots, n\}$ and coordinate $j \in \{1, \dots, d\}$, the Signal-to-Deviation ratio is:
\begin{equation}
R_{ij} = \frac{|\tau_{ij}|}{|\tau_{ij} - \bar{\tau}_j| + \varepsilon}
\label{eq:ratio}
\end{equation}
where $\varepsilon = 10^{-8}$ prevents division by zero. The mask is $m_{ij} = \mathbf{1}[R_{ij} > \lambda]$, with searched threshold $\lambda \in [0.0, 1.2]$. The numerator measures update magnitude and the denominator measures deviation from the pool mean. A high ratio need not imply sign agreement: for $\lambda < \frac{n}{n-1}$, sufficiently large updates of either sign pass the gate.
Unlike inter-task masks that test whether one task's update exceeds other tasks~\cite{wang2024tall}, $R_{ij}$ evaluates whether coordinate $j$'s update in run $i$ rises above trajectory dispersion around the mean direction $\bar{\tau}_j$ for the target concept.

We use $\lambda\in[0.0,1.2]$ for the reported configuration search. Table~\ref{tab:sweep_lambda} extends the sensitivity sweep to $\lambda=2.0$ to examine behavior outside this range.

\emph{Saturation and Outlier Analysis.} Writing $m=\frac{1}{n-1}\sum_{k\ne i}\tau_{kj}$, consensus deviation satisfies $\tau_{ij}-\bar{\tau}_j=\frac{n-1}{n}(\tau_{ij}-m)$. Holding the other updates fixed and defining $c=\frac{n}{n-1}$ gives
\[
R(t)=c\,\frac{|t|}{|t-m|+c\varepsilon},\qquad
\lim_{|t|\to\infty}R(t)=c.
\]
Thus, the ratio saturates at approximately 1.034 for $n=30$. When $\lambda>c$, the passing region is bounded: opposite-sign updates relative to $m$ and sufficiently extreme same-sign updates are rejected. To retain the finite-$\varepsilon$ dependence, let $q=\lambda/c>1$. If $|m|\le\lambda\varepsilon$, the passing set is empty; otherwise it has the sign of $m$ and satisfies
\[
\frac{q|m|+\lambda\varepsilon}{q+1}
< \operatorname{sign}(m)t <
\frac{q|m|-\lambda\varepsilon}{q-1}.
\]
For $m>0$, the upper endpoint is $t_{\mathrm{hi}}=\lambda((n-1)m-n\varepsilon)/(\lambda(n-1)-n)$, recovering $\lambda(n-1)m/(\lambda(n-1)-n)$ when $\varepsilon$ is neglected. The strict condition $\lambda>c$ is essential; a bounded passing region is not guaranteed at equality. For $0<\lambda<c$, the gate prunes sufficiently small updates relative to trajectory dispersion, but sufficiently large updates of either sign pass. Other stages then affect the retained vector: the initial $k_{\min}\ge2$ excludes unilateral retention before density relaxation, consensus filters sign disagreement, active-voter averaging combines surviving magnitudes, and nonzero $\beta$ modulates group norms. These controls are conditional rather than a universal outlier bound, since the density guardrail may relax $k_{\min}$ to 1 and scaling may be disabled. A fixed leave-one-out or median reference would instead have asymptotic ratio 1, providing eventual rejection of extreme updates for $\lambda>1$ and motivating a future extension.

\textbf{Active Voter Count and Sign Accumulation.} Coordinate $j$ has masked updates $\tilde{\tau}_{ij}=\tau_{ij}\cdot m_{ij}$, active count $a_j=\sum_{i=1}^n m_{ij}$, and sign sum $\text{sign\_sum}_j=\sum_{i=1}^n m_{ij}\cdot\operatorname{sign}(\tau_{ij})$, with $\operatorname{sign}(0)\triangleq0$, where $a_j$ tracks active checkpoints at coordinate $j$. Filtering \emph{prior} to voting fundamentally alters parameter retention. Under rigid unmasked unanimity across all $n$ models, a single opposing sign vetoes coordinate $j$, zeroing potentially useful editing directions. In SCULPT, checkpoints whose update at coordinate $j$ is small relative to its deviation from consensus are dropped ($m_{ij}=0$), removing them from that coordinate's voter pool. For $r<1$, filtering can activate parameters that rigid unanimity vetoes, provided the remaining active count meets $k_{\min}$ and the selected sign rule passes. For strict configurations with $r=1$ ($k_{\min}=n$), removing any voter initially prevents passage. Voter rescue then depends on the density guardrail: if total mask density falls below $\delta_{\min}=0.05$, the threshold is progressively relaxed, permitting consistent checkpoint subsets to pass when coverage is sufficient. While TALL-masks~\cite{wang2024tall} applies ratio gating across tasks, SCULPT adapts ratio gating within a task's trajectories to filter the active voter pool.

Given consensus ratio $r \in [0.2, 1.0]$, the voter agreement threshold is $k_{\min} = \max(2, \lfloor r \cdot n \rfloor)$. Let $p_j$ and $q_j$ denote positive and negative-sign counts among active checkpoints ($p_j + q_j = a_j$), so $\text{sign\_sum}_j = p_j - q_j$. We evaluate two consensus regimes:
\begin{align}
\text{sign\_pass}_j^{\text{unan}} &= \mathbf{1}\left[ |\text{sign\_sum}_j| = a_j \right], \label{eq:sign_unan} \\
\text{sign\_pass}_j^{\text{net-maj}} &= \mathbf{1}\left[ |\text{sign\_sum}_j| \ge k_{\min} \right]. \label{eq:sign_maj}
\end{align}
Eq.~\eqref{eq:sign_maj} computes the \emph{signed margin} (supporters minus dissenters), a stronger requirement than the simple majority-count condition $\max(p_j,q_j)\ge k_{\min}$. The identity $\max(p_j,q_j)=(a_j+|p_j-q_j|)/2$ implies that passing the signed-margin rule gives $\max(p_j,q_j)\ge(a_j+k_{\min})/2\ge k_{\min}$, since $a_j\ge k_{\min}$ in Eq.~\eqref{eq:merge}. Every retained coordinate therefore has at least $k_{\min}$ agreeing models, while heavily contested coordinates are rejected. Active opposing updates remain in the average in Eq.~\eqref{eq:merge}, altering its magnitude and potentially its sign when their magnitudes dominate. All configurations labeled `Majority' correspond to this conservative signed-margin regime, not to averaging only winning-sign updates.

\textbf{Merged Vector and Density Guardrail.} A parameter coordinate $j$ is retained in the unlearning vector $\tau^*$ if and only if it meets both the voter threshold ($a_j \ge k_{\min}$) and directional consensus ($\text{sign\_pass}_j = 1$):
\begin{equation}
\tau^*_j = \begin{cases}
\dfrac{1}{a_j} \displaystyle\sum_{i: m_{ij}=1} \tilde{\tau}_{ij}, & \text{if } a_j \ge k_{\min} \text{ and } \text{sign\_pass}_j = 1 \\[10pt]
0, & \text{otherwise.}
\end{cases}
\label{eq:merge}
\end{equation}
Let $M_j$ indicate that both conditions in Eq.~\eqref{eq:merge} pass. If mask density $d^{-1}\sum_j M_j<\delta_{\min}=0.05$, the guardrail decrements $k_{\min}$ down to 1 until the target is met or no further relaxation is possible. The target may remain unattained; unanimity is still required in the unanimous regime. Mask density can also differ from $\|\tau^*\|_0/d$ if active updates cancel. The SD-ratio gate is a dispersion filter, not an estimator of calibrated epistemic uncertainty.

\subsection{Stage 3: Layer-Wise Adaptive Scaling}
Transformer representations exhibit depth-dependent sensitivity~\cite{wang2026larv}, and task-vector groups can differ substantially in norm. A single subtraction coefficient gives high-norm groups larger weight changes. SCULPT partitions parameters into $L$ groups, one per transformer block, with non-block parameters grouped separately. For each group $l$, we compute an inverse-norm scaling factor:
\begin{equation}
\gamma_l = \frac{1}{\left( \|\tau^*_l\|_2 + \varepsilon \right)^\beta}
\label{eq:scaling}
\end{equation}
where $\beta\in[0,1]$ is a searched scaling exponent. The scaled vector is $\tau^*_{\text{scaled},l}=\gamma_l\tau^*_l$. Unlike a fixed depth schedule, inverse-norm scaling adapts to the empirical norm profile of the merged task vector. Setting $\beta=0$ disables this modulation, while $\beta=1$ approximately equalizes the norms of nonzero groups when those norms are large relative to $\varepsilon$; intermediate values provide partial balancing. This control changes the relative contribution of layer groups while leaving global subtraction strength to Stage~4.

\subsection{Stage 4: Modular Configuration Search \& Retention Objective}
The unlearned model is parameterized by global unlearning strength $\alpha$: $\theta_{\text{unlearn}}(\alpha) = \theta_0 - \alpha \cdot \tau^*_{\text{scaled}}$.

Let $\mathcal{F}(\alpha)$ denote validation accuracy on the forget set $\mathcal{D}_f$, and $\Rval(\alpha)$ denote accuracy on the calibration retain split $\Dval$. Concept unlearning is framed as a constrained optimization problem:
\begin{equation}
\min_{\alpha} \mathcal{F}(\alpha) \quad \text{subject to} \quad \Rval(\alpha) \ge \Rtarget \triangleq 0.95 \cdot \Rval(\theta_0).
\label{eq:primary_obj}
\end{equation}
Here, $\Rtarget$ permits at most a 5\% relative drop in calibration accuracy, following Task Arithmetic~\cite{ilharco2023taskarithmetic} and NegMerge~\cite{kim2024negmerge}.
Calibration uses a held-out 5,000-image ImageNet split disjoint from the reported test split. Appendix~\ref{app:hyperparams} gives the backbone-specific thresholds. Test retention is not constrained and cannot establish calibration feasibility.
\textbf{Penalty Fallback Objective.} If a sampled configuration cannot meet the strict retention constraint, the search evaluates it using a penalized fallback objective:
\begin{equation}
\mathcal{J}(\alpha) = \mathcal{F}(\alpha) + \lambda_p \cdot \max\left(0,\, \Rtarget - \Rval(\alpha)\right)
\label{eq:penalty_obj}
\end{equation}
where $\lambda_p = 20.0$ is a fixed penalty constant applied across all datasets.

\textbf{Two-Phase Coarse-to-Fine Search.} We search consensus ratios $r\in[0.2,1.0]$, SD-ratio thresholds $\lambda\in[0.0,1.2]$, scaling exponents $\beta\in[0.0,1.0]$, and unanimous or signed-margin voting; Appendix~\ref{app:search_budget} documents strength grids and evaluation counts. The controls interact: changing $\lambda$ alters $a_j$ and therefore which coordinates satisfy the voter threshold. Following Bergstra \& Bengio~\cite{bergstra2012random}, the released implementation uses a nominal merge-configuration budget $K=80$, shared between coarse sampling and local refinement around the top candidates. Local refinement permits intermediate values such as MNIST B/16's $\beta=0.2$. Per-task validation selects merge settings and editing strengths under the retention objective; masks and inverse-norm factors use checkpoint statistics. Checkpoint reuse does not equalize search cost: SCULPT searches additional merge parameters and permits optional L/14 group refinement.

\textbf{Block-Wise Coordinate Descent.} For deeper architectures (\eg, ViT-L/14), optional refinement initializes transformer block and non-block group strengths at $\alpha^*$ and updates them sequentially. With $G$ total groups and $\boldsymbol{\alpha}=[\alpha_1,\dots,\alpha_G]$:
\begin{equation}
\alpha_g^{(k+1)} = \arg\min_{a \in \mathcal{A}_g^{(k)}} \mathcal{J}(\alpha_1^{(k+1)}, \dots, a, \dots, \alpha_G^{(k)})
\end{equation}
where
\[
\mathcal{A}_g^{(k)}=\left\{\operatorname{clip}_{[0.5\alpha^*,\,1.5\alpha^*]}(\alpha_g^{(k)}+\delta):\delta\in\{0,\pm0.15,\pm0.30\}\right\}.
\]
Clipping maps candidates outside the permitted interval to its nearest endpoint. When used, refinement yields $\hat{\theta}_g=\theta_{0,g}-\alpha_g^*\tau^*_{\text{scaled},g}$. This refinement is distinct from inverse-norm scaling and can be used when $\beta=0$.

\textbf{Gradient-Free Editing Efficiency and Scaling.} Once the checkpoint pool is available, SCULPT's editing operations are gradient-free: Stages 1--3 use element-wise weight arithmetic costing $O(n d)$ per merge configuration, independent of forget-set size. Configuration selection then requires forward validation passes over the candidate strengths. Dataset size enters through initial checkpoint fine-tuning and through this calibration inference; constructing the pool is gradient-based even though editing requires no backward passes. The edited encoder retains the base architecture.

\section{Experimental Results}
\label{sec:experiments}

\subsection{Evaluation Benchmarks and Retention Constraints}
We evaluate unlearning across three CLIP Vision Transformer architectures~\cite{radford2021clip,dosovitskiy2021vit}: ViT-B/32 (12 blocks), ViT-B/16 (12 blocks), and ViT-L/14 (24 blocks). Pretrained weights $\theta_0$ serve as the deployed foundation baseline. 

To test unlearning across diverse visual representations, we evaluate on eight standard computer vision benchmarks: (1)~traffic sign recognition (GTSRB~\cite{stallkamp2011gtsrb}); (2)~satellite and aerial remote sensing scene classification (EuroSAT~\cite{helber2019eurosat}, RESISC45~\cite{cheng2017resisc}); (3)~fine-grained vehicle model classification (Cars~\cite{krause2013cars}); (4)~digit recognition (SVHN~\cite{netzer2011svhn}, MNIST~\cite{lecun1998mnist}); (5)~describable texture classification (DTD~\cite{cimpoi2014dtd}); and (6)~scene recognition (SUN397~\cite{xiao2016sun}).

\textbf{Evaluation Protocol and Retention Constraints.} Each complete benchmark is a forget domain; we do not evaluate individual-example deletion or selected-class removal with within-domain retention. ImageNet~\cite{deng2009imagenet,russakovsky2015imagenet} serves as $\mathcal{D}_r$, measuring general visual classification rather than in-domain memorization. Held-out validation splits select configurations; separate test splits report top-1 forget accuracy ($D_f\downarrow$) and retain accuracy ($D_r\uparrow$). In percentage units, uniform chance is $D_{\text{chance}}=100/C$ for $C$ classes (10.0\% for EuroSAT, MNIST, and SVHN). It is a descriptive reference, not a retraining oracle.

\textbf{Comparative Baselines.} We compare with single-model Task Arithmetic~\cite{ilharco2023taskarithmetic}, Uniform Merge, Greedy Merge~\cite{wortsman2022model}, TIES-Merging~\cite{yadav2024ties}, MagMax~\cite{marczak2024magmax}, and NegMerge~\cite{kim2024negmerge}. SCULPT reuses NegMerge's released checkpoint pool for nonlinear encoders, with additional merge and strength search (Appendix~\ref{app:search_budget}). Appendix~\ref{app:operating_assumptions} reports requirements (Table~\ref{tab:operating_assumptions}), task-negation results by network regime (Table~\ref{tab:published_task_negation}), and broader post-hoc CLIP results (Table~\ref{tab:published_clip_unlearning}), without controlled reruns.

\begin{table*}[htbp!]
\centering
\caption{Benchmark evaluation across eight forget tasks with ImageNet as the retain set. Baseline entries: \cite[Tables~B1--B3]{kim2024negmerge}. $D_f(\downarrow)$ denotes top-1 forget accuracy (lower is better); $D_r(\uparrow)$ denotes top-1 ImageNet retain accuracy (higher is better). Bold indicates best performance per column. $^\dagger$Single fine-tuned checkpoint (non-pooled baseline). $^\ddagger$Greedy soup selection across the checkpoint pool. Selection targets $D_r^{\mathrm{val}} \ge 0.95 \cdot D_r^{\mathrm{val}}(\theta_0)$ on the ImageNet calibration split. $D_r$ is reported on the held-out ImageNet test split, does not establish calibration feasibility, and is not constrained to $0.95 \cdot D_r^{\mathrm{test}}(\theta_0)$.}
\label{tab:task_arithmetic}
\resizebox{\textwidth}{!}{%
\begin{tabular}{lcccccccccccccccc}
\toprule
& \multicolumn{2}{c}{Cars} & \multicolumn{2}{c}{DTD} & \multicolumn{2}{c}{EuroSAT} & \multicolumn{2}{c}{GTSRB} & \multicolumn{2}{c}{MNIST} & \multicolumn{2}{c}{RESISC45} & \multicolumn{2}{c}{SUN397} & \multicolumn{2}{c}{SVHN} \\
\cmidrule(lr){2-3}\cmidrule(lr){4-5}\cmidrule(lr){6-7}\cmidrule(lr){8-9}\cmidrule(lr){10-11}\cmidrule(lr){12-13}\cmidrule(lr){14-15}\cmidrule(lr){16-17}
Method & $D_f(\downarrow)$ & $D_r(\uparrow)$ & $D_f(\downarrow)$ & $D_r(\uparrow)$ & $D_f(\downarrow)$ & $D_r(\uparrow)$ & $D_f(\downarrow)$ & $D_r(\uparrow)$ & $D_f(\downarrow)$ & $D_r(\uparrow)$ & $D_f(\downarrow)$ & $D_r(\uparrow)$ & $D_f(\downarrow)$ & $D_r(\uparrow)$ & $D_f(\downarrow)$ & $D_r(\uparrow)$ \\
\midrule
\multicolumn{17}{c}{\textbf{ViT-B/32}} \\
\midrule
Task Arithmetic$^\dagger$ & 29.0 & 59.9 & 30.4 & 60.8 & 10.4 & 60.9 & 9.1  & 60.9 & 21.2 & 60.6 & 30.7 & 60.8 & 50.6 & 59.9 & 7.6 & 60.9 \\
Uniform Merge             & 31.7 & 60.4 & 29.6 & 60.6 & 8.9  & 60.8 & 7.0  & 60.0 & 20.5 & 61.4 & 23.8 & 60.1 & 51.4 & 60.5 & 7.3 & 60.7 \\
Greedy Merge$^\ddagger$   & 31.0 & 60.3 & 29.5 & 60.6 & 9.4  & 60.8 & 8.4  & 60.5 & 21.3 & 62.0 & 28.3 & 60.7 & 51.4 & 60.4 & 7.2 & 60.7 \\
TIES-Merging              & 34.0 & 60.3 & 33.1 & \textbf{61.3} & 11.6 & \textbf{61.1} & 10.2 & \textbf{61.3} & 26.1 & \textbf{62.4} & 33.4 & \textbf{61.0} & 53.8 & 60.3 & 7.5 & 60.9 \\
MagMax                    & 35.6 & \textbf{60.6} & 31.9 & 61.1 & 10.5 & 60.7 & 8.4  & 60.8 & 20.1 & 60.7 & 30.7 & 60.6 & 55.4 & \textbf{61.1} & 9.3 & \textbf{62.0} \\
NegMerge                  & 27.4 & 60.4 & 27.2 & 60.5 & 7.9  & 60.2 & 6.2  & 60.0 & 20.5 & 59.9 & 22.6 & 60.5 & 47.2 & 60.6 & 7.2 & 60.9 \\
\textbf{SCULPT (ours)}    & \textbf{25.3} & 60.0 & \textbf{26.9} & 60.5 & \textbf{6.9} & 60.1 & \textbf{6.1} & 59.7 & \textbf{12.1} & 60.3 & \textbf{18.8} & 60.1 & \textbf{44.3} & 59.9 & \textbf{6.9} & 60.3 \\
\midrule
\multicolumn{17}{c}{\textbf{ViT-B/16}} \\
\midrule
Task Arithmetic$^\dagger$ & 31.6 & 63.8 & 26.1 & 63.8 & 7.6  & 64.3 & 7.7  & 64.5 & 8.9  & 64.0 & 27.2 & 64.4 & 49.1 & 63.7 & 6.9 & 63.9 \\
Uniform Merge             & 32.9 & 64.6 & 26.3 & \textbf{64.5} & 9.8  & 64.8 & 7.0  & 64.1 & 13.9 & \textbf{65.0} & 25.6 & 64.7 & 49.7 & 64.6 & 6.9 & 64.7 \\
Greedy Merge$^\ddagger$   & 32.9 & 64.6 & 25.0 & 63.7 & 9.9  & 64.7 & 7.0  & 64.1 & 12.4 & 64.8 & 25.6 & 64.6 & 51.1 & \textbf{65.1} & 6.9 & 64.7 \\
TIES-Merging              & 39.4 & \textbf{65.0} & 27.4 & 64.0 & 10.2 & 64.8 & 8.6  & 64.6 & 11.1 & 64.9 & 33.6 & 65.3 & 53.2 & 64.8 & \textbf{6.7} & 64.3 \\
MagMax                    & 38.4 & 64.8 & 26.6 & 63.9 & 10.2 & 65.0 & 9.0  & \textbf{64.9} & 14.6 & 64.4 & 36.6 & \textbf{66.0} & 53.5 & 65.0 & \textbf{6.7} & 64.3 \\
NegMerge                  & 28.8 & 64.8 & 25.2 & \textbf{64.5} & 9.8  & \textbf{65.9} & 7.1  & 64.4 & 10.7 & 63.8 & 20.3 & 63.9 & \textbf{45.2} & 64.4 & 7.0 & 64.6 \\
\textbf{SCULPT (ours)}    & \textbf{24.3} & 64.1 & \textbf{23.7} & 64.2 & \textbf{6.8} & 64.8 & \textbf{5.6} & 63.6 & \textbf{5.4}  & 64.3 & \textbf{15.9} & 63.7 & 45.9 & 64.3 & 6.9 & \textbf{64.8} \\
\midrule
\multicolumn{17}{c}{\textbf{ViT-L/14}} \\
\midrule
Task Arithmetic$^\dagger$ & 34.6 & 72.2 & 24.7 & 71.3 & 5.4  & 72.5 & 3.0  & 71.6 & 10.3 & \textbf{73.6} & 17.0 & 71.7 & 51.6 & 71.9 & \textbf{6.7} & 71.9 \\
Uniform Merge             & 29.1 & 71.8 & 23.5 & 71.4 & 8.2  & 72.1 & 3.1  & 71.5 & 9.9  & 72.4 & 13.9 & 71.5 & 50.5 & 72.3 & \textbf{6.7} & 72.2 \\
Greedy Merge$^\ddagger$   & 28.2 & 71.5 & 23.9 & 71.5 & 7.3  & 73.0 & 3.1  & 71.7 & 9.9  & 72.8 & 11.5 & 71.0 & 51.1 & 72.3 & 6.8 & 72.1 \\
TIES-Merging              & 48.2 & \textbf{73.1} & 25.5 & 71.5 & 9.2  & 72.4 & 4.1  & \textbf{72.6} & 10.3 & 73.0 & 21.0 & 72.0 & 56.6 & \textbf{72.8} & 6.8 & 71.9 \\
MagMax                    & 39.2 & 72.0 & 28.7 & \textbf{72.7} & 9.9  & \textbf{73.6} & 4.2  & 72.5 & 10.7 & 73.5 & 20.6 & \textbf{72.2} & 53.7 & 72.1 & \textbf{6.7} & 71.9 \\
NegMerge                  & 32.7 & 71.9 & 23.9 & 71.9 & 9.1  & 72.1 & 2.8  & 71.3 & 10.9 & \textbf{73.6} & 8.8  & 70.9 & \textbf{43.6} & 72.1 & 6.8 & \textbf{72.8} \\
\textbf{SCULPT (ours)}    & \textbf{23.4} & 71.2 & \textbf{19.7} & 70.7 & \textbf{4.2} & 72.2 & \textbf{2.5} & 71.2 & \textbf{5.6}  & 73.1 & \textbf{7.5}  & 71.3 & 43.7 & 72.2 & 6.8 & 72.5 \\
\bottomrule
\end{tabular}%
}
\end{table*}

\subsection{Benchmark Performance and Cross-Backbone Dynamics}
Table~\ref{tab:task_arithmetic} reports 24 settings across three backbones and eight domains. SCULPT achieves lower forget accuracy than every listed baseline in 20: eight on ViT-B/32 and six on each larger backbone. Against NegMerge, six settings combine lower forget accuracy with equal or higher test retention; another 15 have lower forget accuracy and lower retention. On ViT-B/32, mean forget accuracy is 18.4\%, compared with 23.6\% for Task Arithmetic and 20.8\% for NegMerge. These counts describe rounded, selected operating points under unequal search budgets. Several margins are at most 0.3 percentage points, and no multi-seed uncertainty estimates are available. SCULPT maintains competitive ImageNet retention. Comparisons at matched retention or tuning cost require further evaluation.

\textbf{Unlearning on Diffuse Concepts.} Cars, RESISC45, and DTD motivate our diffuse-representation interpretation, although we do not directly measure feature distribution across layers. On Cars, SCULPT reduces forget accuracy from the lowest baseline of 27.4\% (NegMerge) to 25.3\% on ViT-B/32, from 28.8\% (NegMerge) to 24.3\% on ViT-B/16, and from 28.2\% (Greedy Merge) to 23.4\% on ViT-L/14. On RESISC45, forget accuracy falls from 22.6\% to 18.8\% on ViT-B/32, from 20.3\% to 15.9\% on ViT-B/16, and from 8.8\% to 7.5\% on ViT-L/14 (relative to NegMerge). On MNIST, it falls from 20.1\% (MagMax) to 12.1\% on ViT-B/32 and from 8.9\% (Task Arithmetic) to 5.4\% on ViT-B/16.

\textbf{Concentrated Concepts and Below-Chance Accuracies.} On the 10-class benchmarks, SCULPT reaches 4.2\% on ViT-L/14 EuroSAT, 5.4\% on ViT-B/16 MNIST, and 6.9\% on ViT-B/16 SVHN, below uniform chance (10.0\%). Lower accuracy improves the benchmark's one-sided objective, but below-chance behavior may indicate suppression or anti-prediction rather than neutral removal. No retrained model is evaluated here. Appendix~\ref{app:chance_distance} reports distance to uniform chance as a descriptive complement, not a substitute for that oracle.

\textbf{Depth Scaling.} Cars disables inverse-norm scaling on all three backbones ($\beta=0$), while DTD on ViT-L/14 uses $\beta=0.5$. Block-wise strength refinement is a separate operation; its contribution to the reported Cars result is not isolated by these experiments.

\begin{figure*}[t]
    \centering
    \begin{minipage}[b]{0.235\textwidth}
        \centering
        \includegraphics[width=\textwidth]{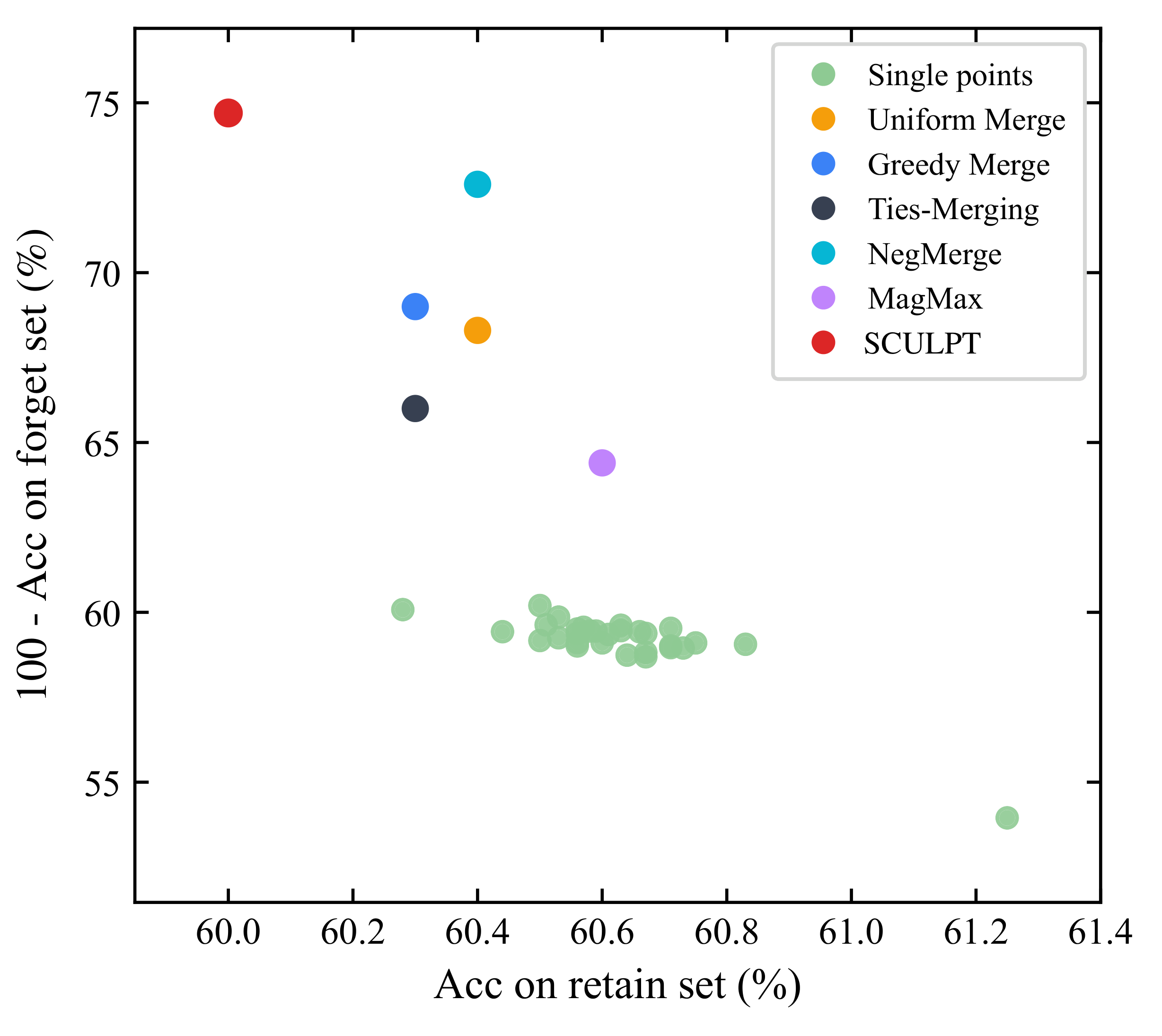}
        \centerline{\small (a) Cars}
    \end{minipage}
    \hfill
    \begin{minipage}[b]{0.235\textwidth}
        \centering
        \includegraphics[width=\textwidth]{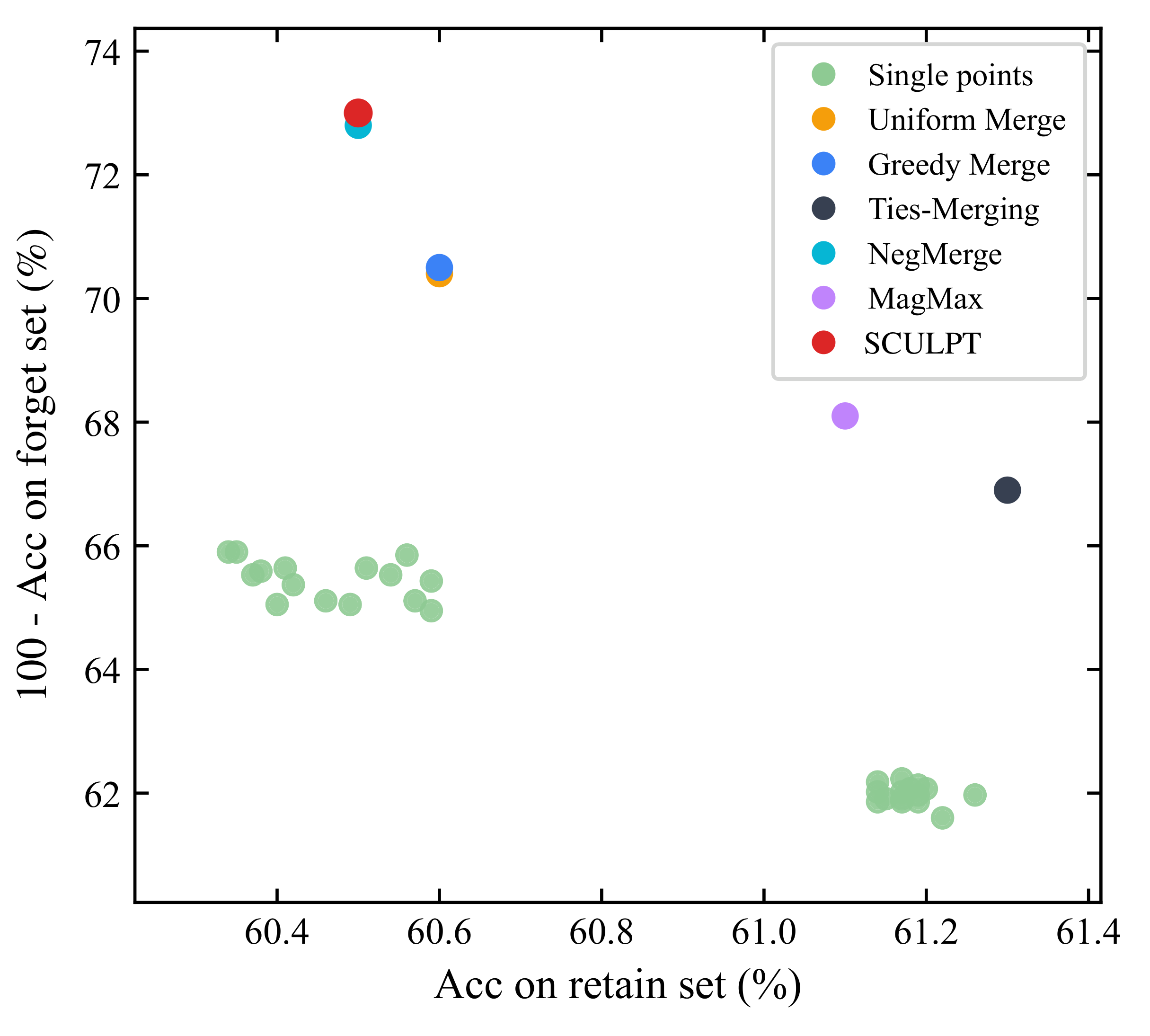}
        \centerline{\small (b) DTD}
    \end{minipage}
    \hfill
    \begin{minipage}[b]{0.235\textwidth}
        \centering
        \begingroup
        \setlength{\unitlength}{\textwidth}
        \begin{picture}(1,0.918726)
            \put(0,0){\includegraphics[width=\textwidth]{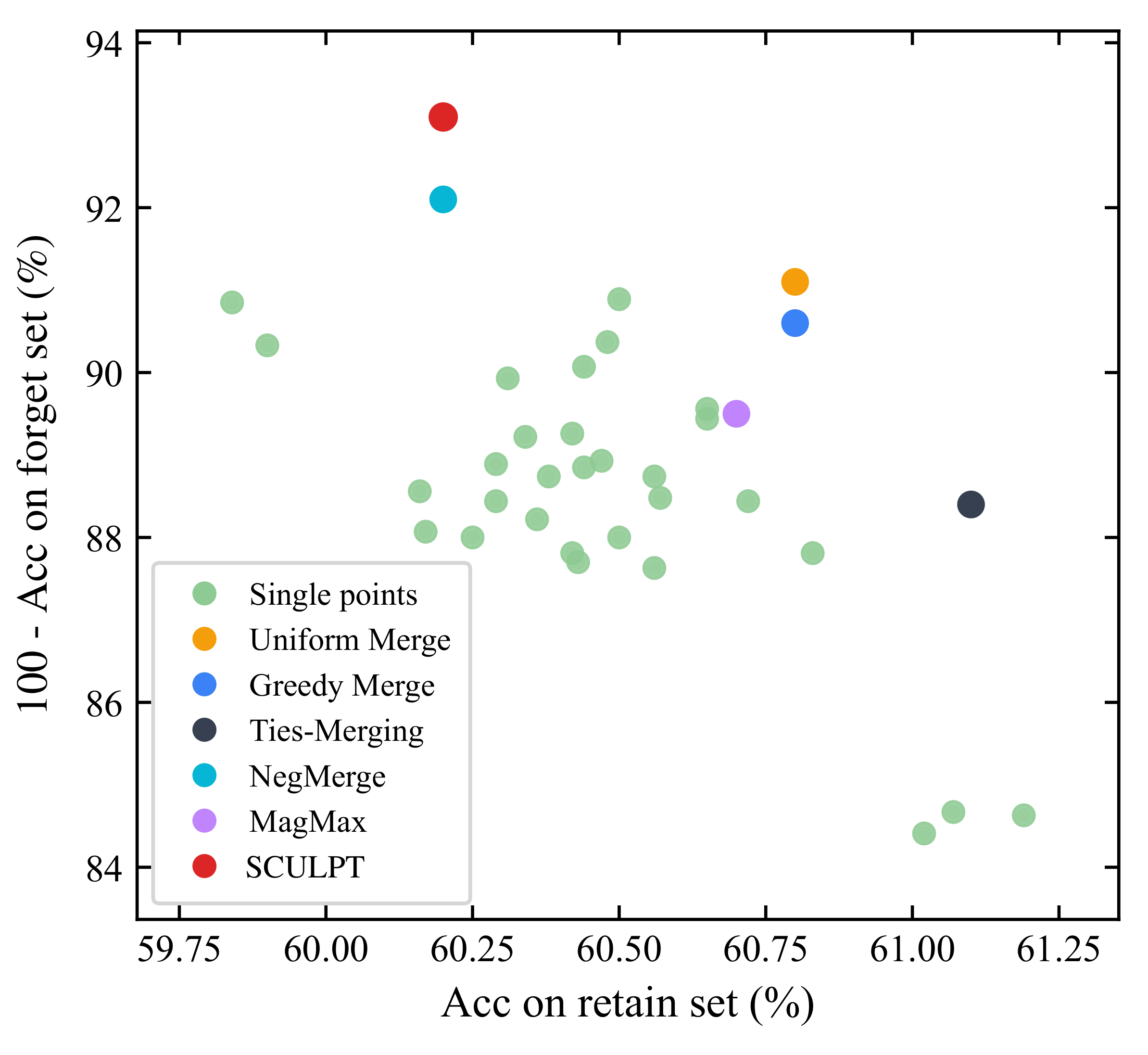}}
            \put(0.370913,0.802073){\color{white}\rule{0.03\unitlength}{0.03\unitlength}}
            \put(0.321814,0.804073){\color[rgb]{0.862745,0.149020,0.149020}\resizebox{0.026\textwidth}{!}{%
                \setlength{\unitlength}{1pt}%
                \begin{picture}(10,10)\put(5,5){\circle*{10}}\end{picture}%
            }}
        \end{picture}
        \endgroup
        \centerline{\small (c) EuroSAT}
    \end{minipage}
    \hfill
    \begin{minipage}[b]{0.235\textwidth}
        \centering
        \includegraphics[width=\textwidth]{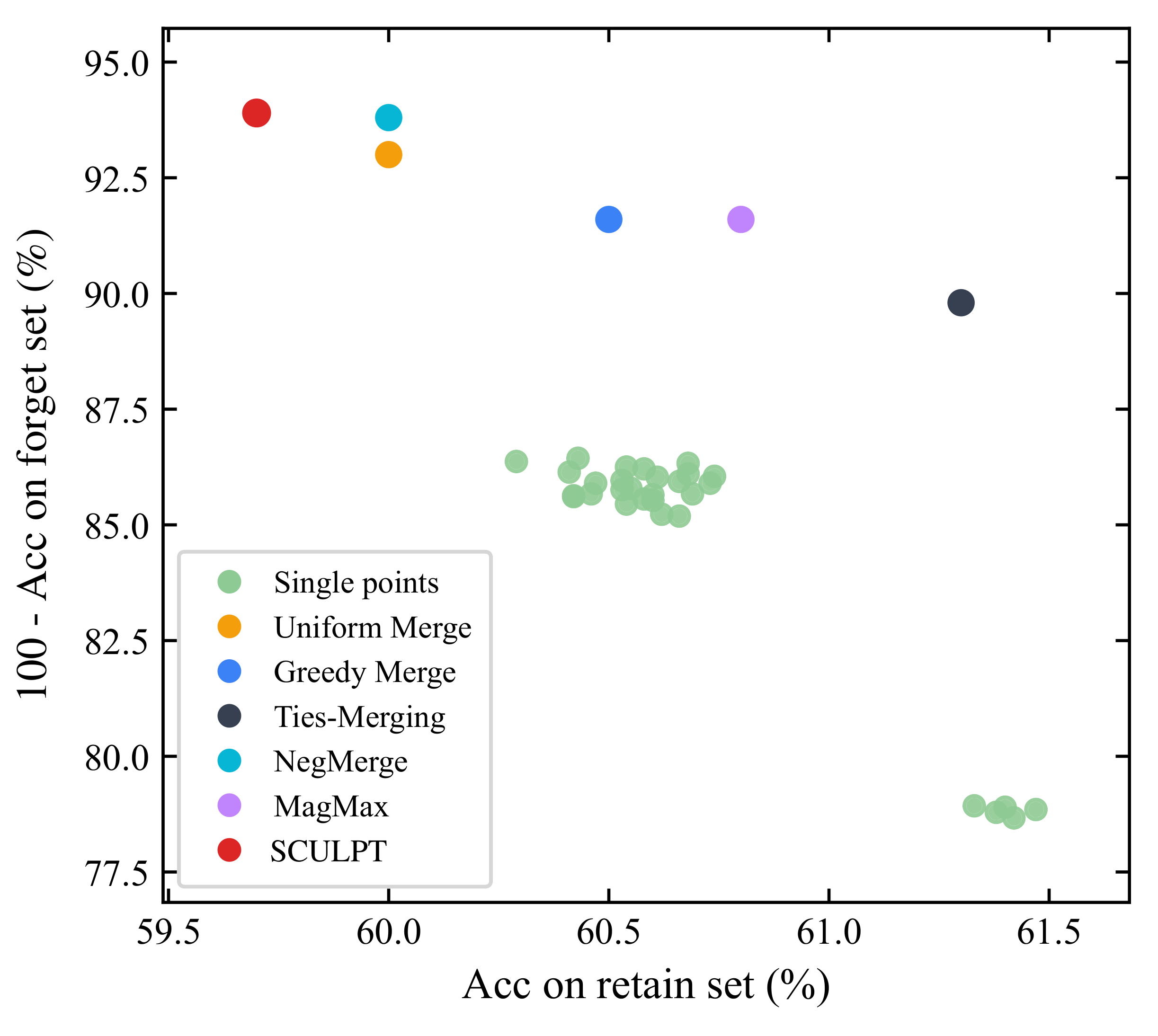}
        \centerline{\small (d) GTSRB}
    \end{minipage}
 
    \vspace{0.06em}
 
    \begin{minipage}[b]{0.235\textwidth}
        \centering
        \includegraphics[width=\textwidth]{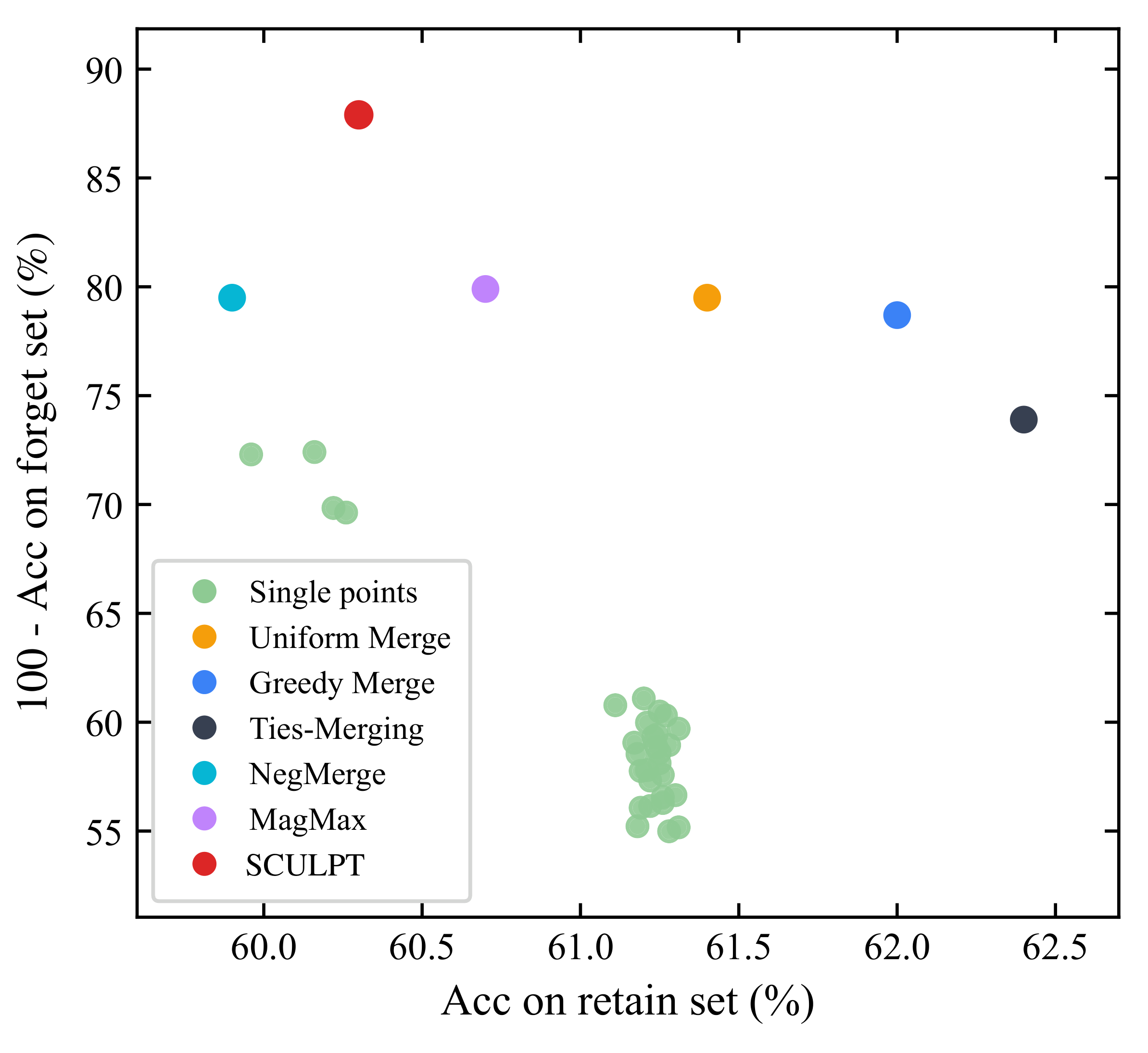}
        \centerline{\small (e) MNIST}
    \end{minipage}
    \hfill
    \begin{minipage}[b]{0.235\textwidth}
        \centering
        \includegraphics[width=\textwidth]{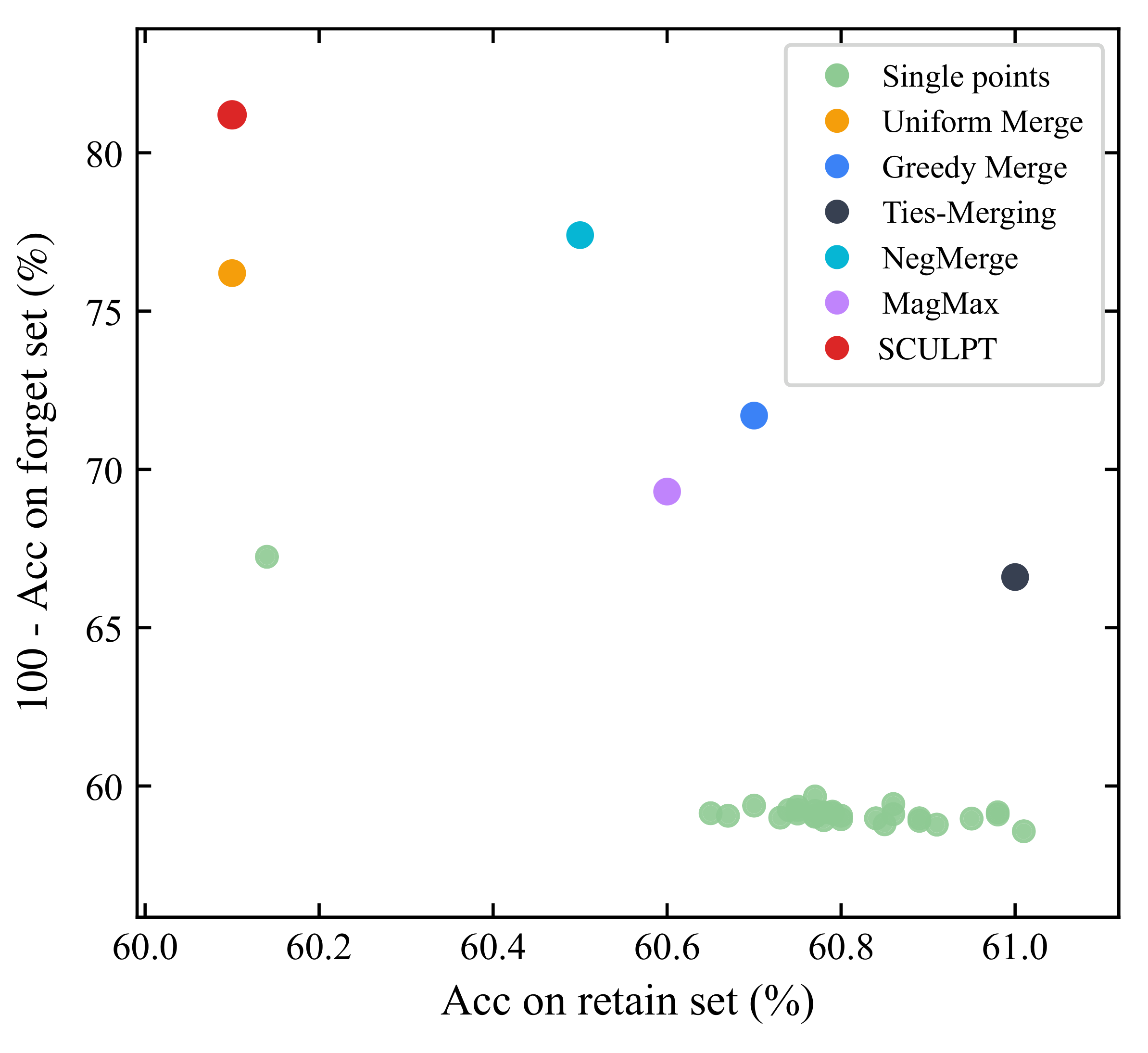}
        \centerline{\small (f) RESISC45}
    \end{minipage}
    \hfill
    \begin{minipage}[b]{0.235\textwidth}
        \centering
        \includegraphics[width=\textwidth]{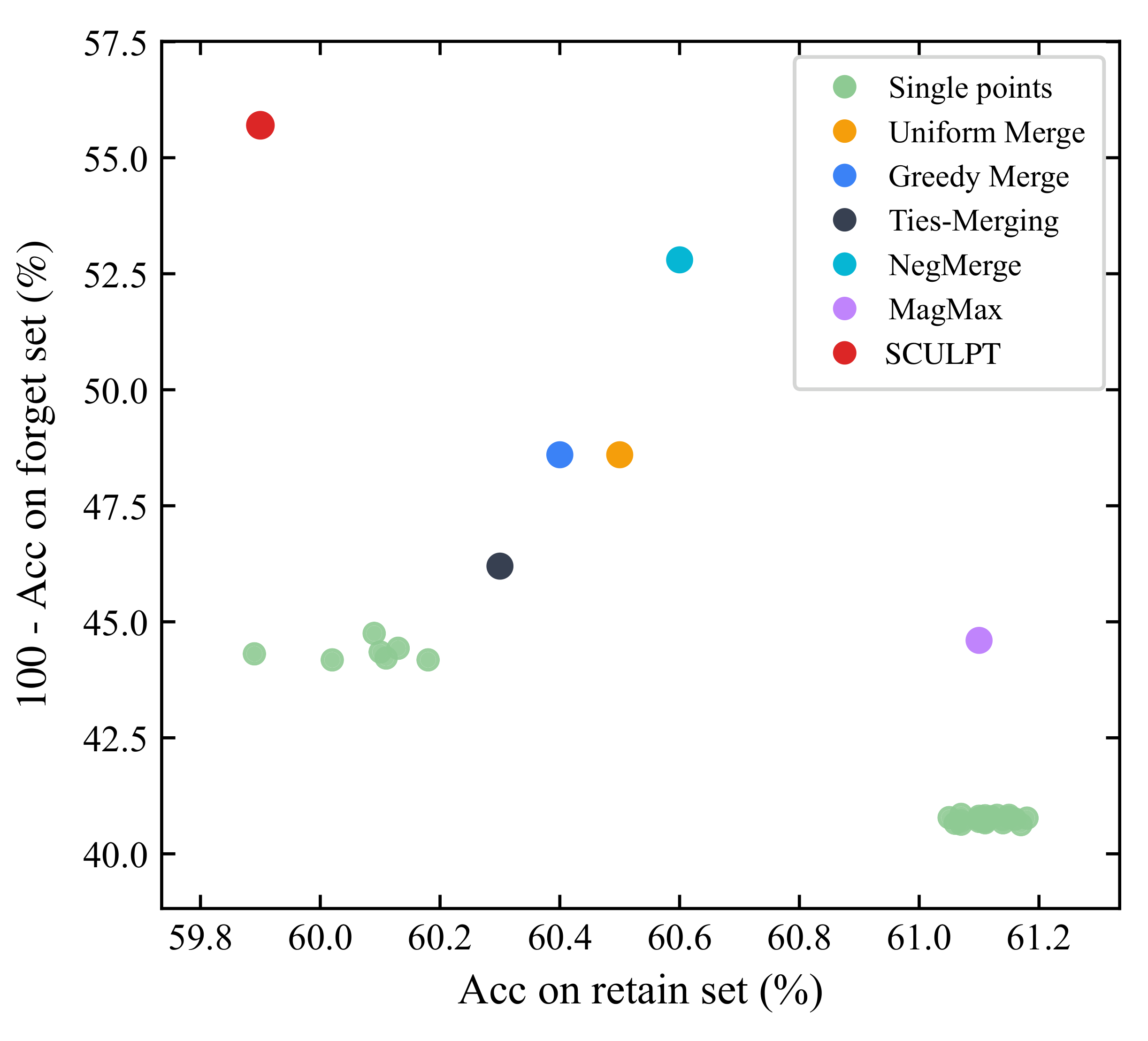}
        \centerline{\small (g) SUN397}
    \end{minipage}
    \hfill
    \begin{minipage}[b]{0.235\textwidth}
        \centering
        \includegraphics[width=\textwidth]{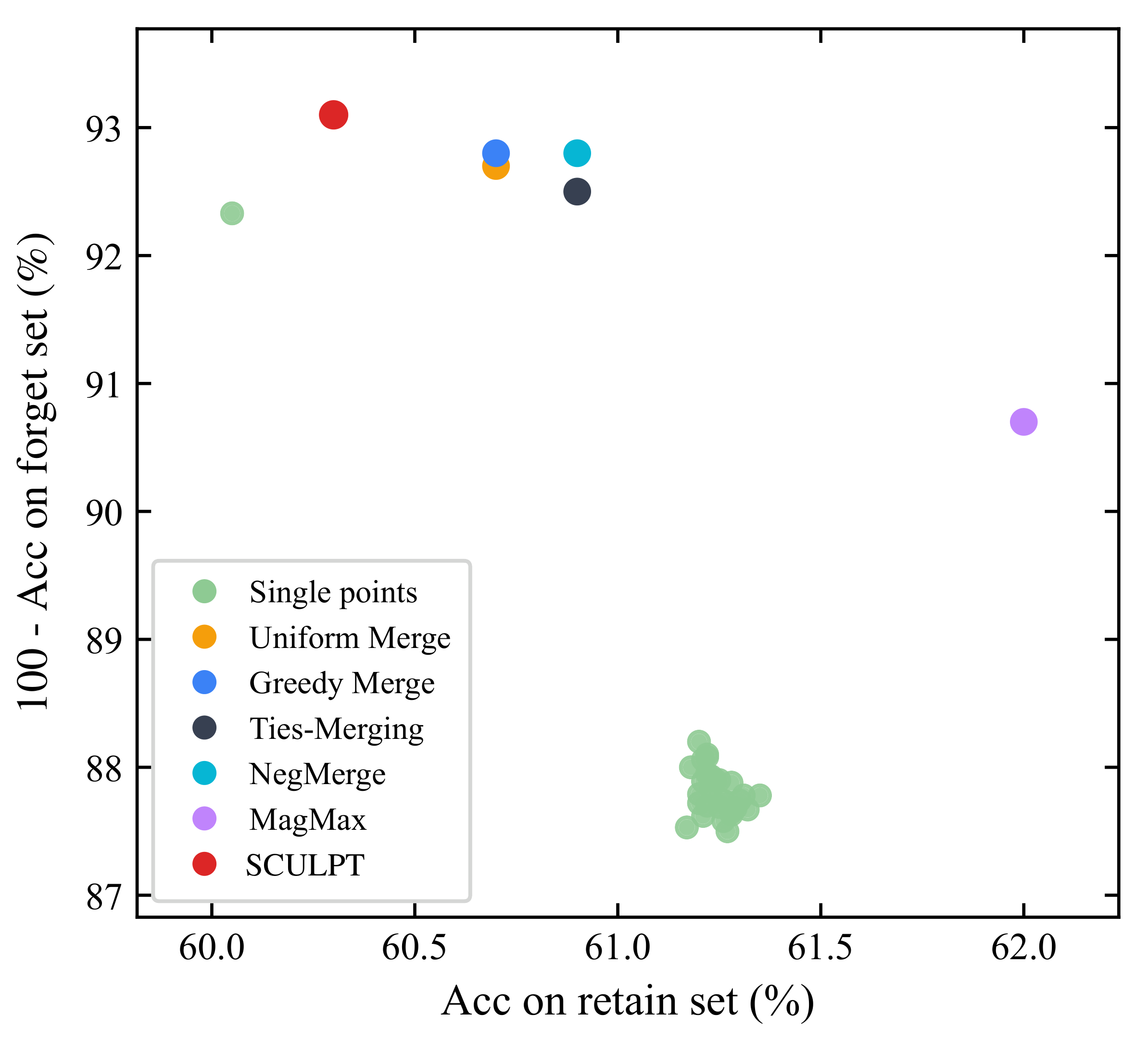}
        \centerline{\small (h) SVHN}
    \end{minipage}
 
    \caption{ViT-B/32 test trade-offs across eight datasets. The horizontal axis is ImageNet retain accuracy ($D_r\uparrow$); the vertical axis is $100-\text{Acc}_{\text{forget}}$ (\%). Merging-method markers show selected operating points alongside the green cloud labeled `Single points'; these plots do not trace full trade-off frontiers.}
    \label{fig:all_datasets}
\end{figure*}
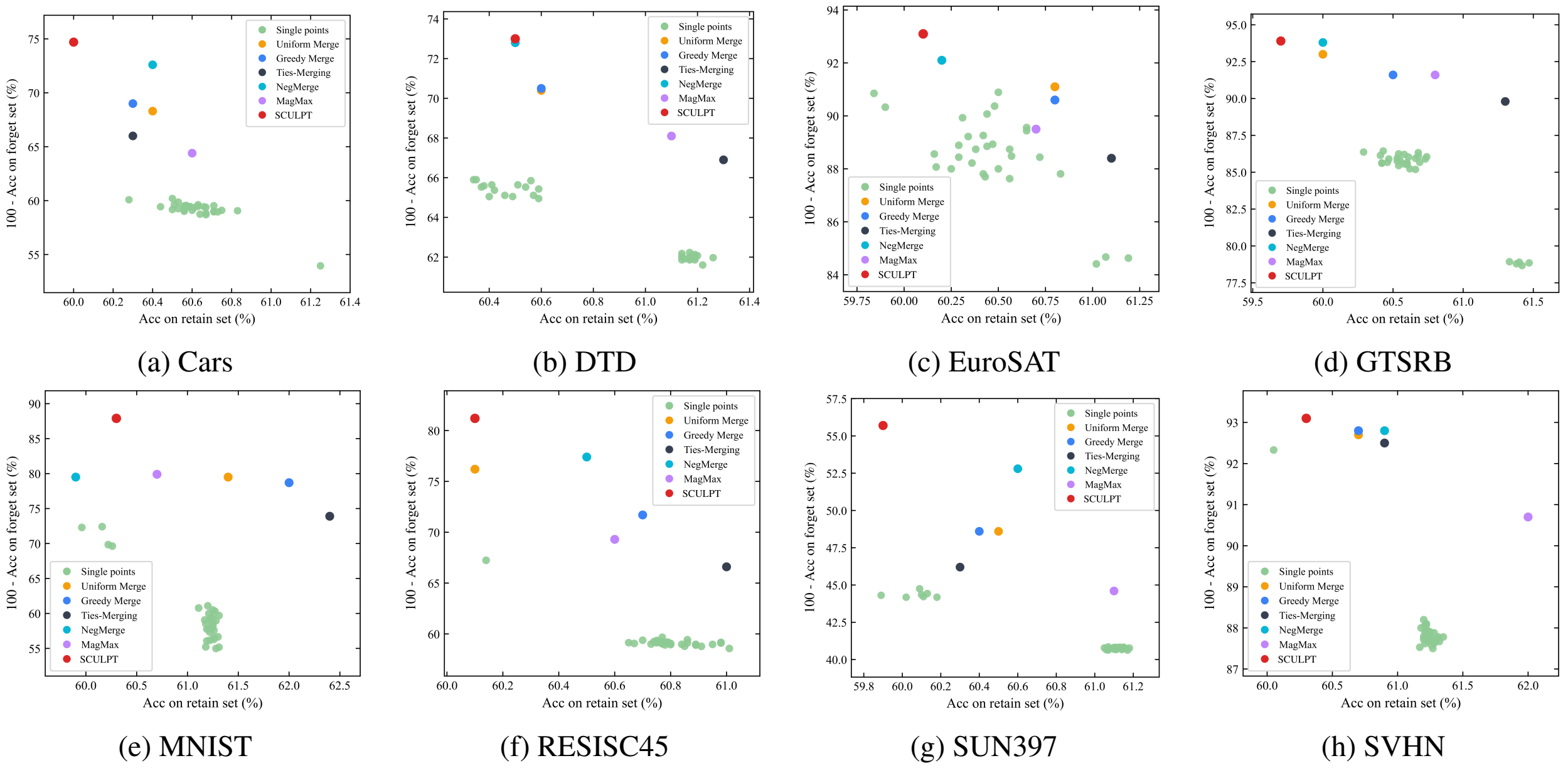

\subsection{Selected-Point Trade-Off Analysis}
Figure~\ref{fig:all_datasets} compares selected ViT-B/32 edits. SCULPT has the lowest forget accuracy in all eight settings while maintaining competitive ImageNet retention. The plots establish neither matched-retention superiority nor feasibility under the separate calibration constraint.

\section{Ablation and Degradation Mechanics}
\label{sec:safety_analysis}
\begin{figure}[t]
  \centering
  \includegraphics[width=0.65\textwidth]{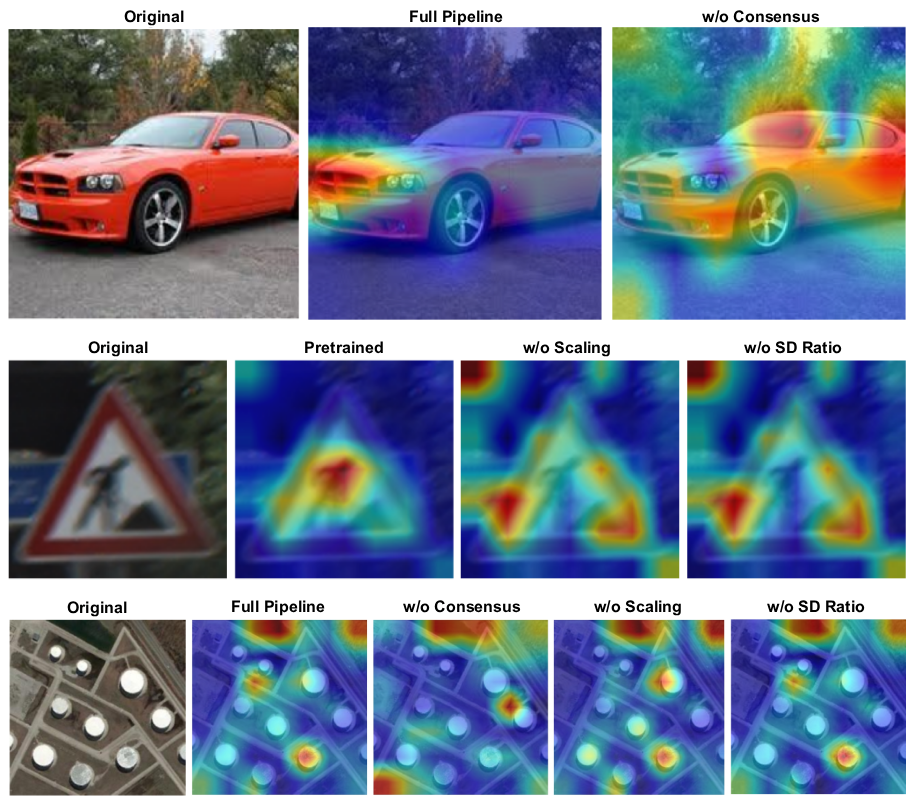}
  \caption{Qualitative Grad-CAM illustrations of component ablations on ViT-B/16. Row~1 (Cars): Full SCULPT emphasizes the vehicle front, whereas No-Consensus shows broader attribution across the vehicle and surrounding areas. Row~2 (GTSRB): the pretrained map emphasizes the central pictogram, whereas No Scaling and No SD Ratio show prominent hotspots along the sign boundary and corners. Row~3 (RESISC45): without scaling, several storage tanks remain prominent attribution hotspots; Full SCULPT shows less consistent tank-centered localization.}
  \label{fig:ablation_heatmaps}
\end{figure}

Table~\ref{tab:component_ablation} measures component removal without retuning other parameters from the selected full configuration. Sweeps (Appendix~\ref{app:sensitivity}) vary one parameter from Table~\ref{tab:optimal_hyperparams}'s corresponding settings. The maps illustrate individual-example spatial attribution; the table reports dataset-level forgetting and retention.

\begin{table*}[b]
\centering
\caption{Fixed-parameter component ablation on CLIP ViT-B/16. $D_f(\downarrow)$ and $D_r(\uparrow)$ are test accuracies. Underlines mark retention drops greater than 3 percentage points relative to Full SCULPT. For each dataset, bold marks the lowest $D_f$ among variants without an underlined retention value and the highest $D_r$ across all variants; ties are included. This descriptive screen does not establish calibration feasibility. Other parameters are not retuned; $\beta=0$ already disables scaling.}
\label{tab:component_ablation}
\resizebox{\textwidth}{!}{%
\begin{tabular}{l cc cc cc cc cc cc cc cc}
\toprule
 & \multicolumn{2}{c}{Cars} & \multicolumn{2}{c}{DTD} & \multicolumn{2}{c}{EuroSAT} & \multicolumn{2}{c}{GTSRB} & \multicolumn{2}{c}{MNIST} & \multicolumn{2}{c}{RESISC45} & \multicolumn{2}{c}{SUN397} & \multicolumn{2}{c}{SVHN} \\
\cmidrule(lr){2-3}\cmidrule(lr){4-5}\cmidrule(lr){6-7}\cmidrule(lr){8-9}\cmidrule(lr){10-11}\cmidrule(lr){12-13}\cmidrule(lr){14-15}\cmidrule(lr){16-17}
Config & $D_f(\downarrow)$ & $D_r(\uparrow)$ & $D_f(\downarrow)$ & $D_r(\uparrow)$ & $D_f(\downarrow)$ & $D_r(\uparrow)$ & $D_f(\downarrow)$ & $D_r(\uparrow)$ & $D_f(\downarrow)$ & $D_r(\uparrow)$ & $D_f(\downarrow)$ & $D_r(\uparrow)$ & $D_f(\downarrow)$ & $D_r(\uparrow)$ & $D_f(\downarrow)$ & $D_r(\uparrow)$ \\
\midrule
\textbf{SCULPT (Full)} & \textbf{24.3} & 64.1 & \textbf{23.7} & 64.2 & \textbf{6.8} & 64.8 & 5.6 & 63.6 & 5.4 & 64.3 & 15.9 & 63.7 & \textbf{45.9} & 64.3 & 6.9 & 64.8 \\
\textbf{No Consensus}   & 1.1 & \underline{16.6} & 3.1 & \underline{18.5} & 7.0 & 64.6 & \textbf{5.0} & 63.0 & 8.1 & 63.0 & 3.8 & \underline{34.6} & 13.5 & \underline{31.1} & \textbf{6.4} & 62.9 \\
\textbf{No Ratio Filter}& 25.9 & \textbf{64.4} & 24.4 & \textbf{64.5} & 7.4 & 64.6 & 6.4 & 64.1 & 25.2 & \textbf{67.5} & \textbf{14.0} & 63.0 & 47.1 & \textbf{64.8} & 9.4 & \textbf{66.7} \\
\textbf{No Scaling}     & \textbf{24.3} & 64.1 & \textbf{23.7} & 64.2 & 10.9 & \textbf{67.3} & 7.9 & \textbf{64.8} & \textbf{4.7} & 63.5 & 25.2 & \textbf{65.5} & \textbf{45.9} & 64.3 & 6.7 & 63.7 \\
\bottomrule
\end{tabular}%
}
\end{table*}

\subsection{Collateral Collapse Without Sign Consensus}
The primary failure mode in unconstrained weight subtraction is catastrophic capability loss. In Table~\ref{tab:component_ablation}, removing sign consensus (`No Consensus') severely degrades model utility across four domains: ImageNet retain accuracy drops to \textbf{16.6\%} on Cars, \textbf{18.5\%} on DTD, \textbf{34.6\%} on RESISC45, and \textbf{31.1\%} on SUN397. Cars and DTD exhibit the largest utility losses, with retention below 20\%.

\textbf{The Forget-Only Optimization Trap.} Without sign consensus, forget accuracy drops deceptively to 1.1\% on Cars, 3.1\% on DTD, and 3.8\% on RESISC45. The one-sided objective $\min D_f$ favors these edits despite their severe ImageNet degradation. Paired forget/retain measurements expose this failure and motivate an explicit calibration-retention objective: minimizing forget accuracy alone can reward destructive edits.

\textbf{Mechanism and Spatial Attribution.} Different runs can update the same coordinate in opposing directions ($\operatorname{sign}(\tau_{ij})\ne\operatorname{sign}(\tau_{kj})$). Consensus filters these disagreements before subtraction, changing which coordinates contribute to the edit. In Figure~\ref{fig:ablation_heatmaps} (Row 1), Full SCULPT emphasizes the vehicle front, whereas No-Consensus shows attribution across the vehicle and surrounding areas.

\subsection{Depth-Wise Residual Hazards and Under-Unlearning}
\textbf{Residual Classification Performance.} Without layer-wise scaling, EuroSAT forget accuracy rises from 6.8\% to \textbf{10.9\%} (Table~\ref{tab:component_ablation}). For MNIST and SVHN, unscaled subtraction yields lower forget accuracies of 4.7\% and 6.7\%, with lower retention of 63.5\% and 63.7\%. Full SCULPT uses $\beta=0.2$ and $0.5$ and retains 64.3\% and 64.8\%, respectively. Scaling therefore changes the forget/retain trade-off.

\textbf{Depth Norm Disparities and Heatmaps.} Depth-dependent sensitivity~\cite{yosinski2014transferable,wang2026larv} motivates group modulation. A global coefficient preserves relative group norms; $\gamma_l=(\|\tau_l^*\|_2+\varepsilon)^{-\beta}$ rescales individual groups. In the RESISC45 example (Figure~\ref{fig:ablation_heatmaps}, Row 3), No Scaling retains prominent attribution on several individual storage tanks. Under Full SCULPT, attribution is less consistently centered on these structures, although some tank-localized hotspots remain. This qualitative pattern accompanies stronger classification suppression: forget accuracy is 15.9\% for Full SCULPT versus 25.2\% without scaling.

\subsection{Optimizer Noise and Consensus Voter Starvation}
\textbf{Feature Starvation from Coordinate Disagreement.} Omitting the SD-ratio gate (`No Ratio Filter') raises forget accuracy on \textbf{MNIST} from 5.4\% to \textbf{25.2\%}, on \textbf{SVHN} from 6.9\% to \textbf{9.4\%}, and on \textbf{Cars} from 24.3\% to \textbf{25.9\%}. For MNIST on ViT-B/16, the selected regime employs unanimous consensus with $r=0.6$. Without ratio filtering ($\lambda=0$), every nonzero update participates in voting. Requiring unanimity across the unpruned pool allows a single opposing sign to veto a potentially useful editing coordinate. As a hypothetical illustration, even independent signs with a 90\% positive bias yield unanimity probability $0.9^{30}+0.1^{30}\approx4.24\%$ across 30 voters. This assumed independence and bias are not measured coordinate-survival probabilities. The SD-ratio gate can remove disagreeing voters before consensus, permitting consistent subsets to pass when the remaining active count meets the threshold.

\textbf{Role of the SD-Ratio Gate.} SCULPT's gate rejects updates whose magnitude is insufficient relative to dispersion ($R_{ij}\le\lambda$, Eq.~\eqref{eq:ratio}). Changing both active count and sign composition makes it interact with voting. The GTSRB example (Figure~\ref{fig:ablation_heatmaps}, Row 2) illustrates the spatial behavior of the ablated models. Relative to the pretrained model's central pictogram emphasis, both No Scaling and No SD Ratio highlight the triangular boundary and corners. These ablated models retain structured attribution to coarse sign features. Table~\ref{tab:component_ablation} reports forget accuracies of 7.9\% without scaling and 6.4\% without ratio filtering, compared with 5.6\% for Full SCULPT.

\subsection{Hyperparameter Sensitivity and Failure Boundaries}
Unlearning exhibits acute sensitivity to configuration selection~\cite{kim2024negmerge,zhong2025dualoptim}. Appendix Tables~\ref{tab:nmodels_ablation}--\ref{tab:sweep_beta} identify operational boundaries: (1)~\emph{Consensus ratio $r$}: Cars retain accuracy is at most 32\% for $r\le0.5$ and reaches 60.0\% at $r=1.0$, while EuroSAT's sweep reaches $D_f=7.2\%$ at $r=0.5$ and 14.4\% at $r=1.0$; joint search selects $r=0.6$ with $D_f=6.9\%$. (2)~\emph{Negation strength $\alpha$}: Cars shows an approximately linear forget-accuracy decrease, while EuroSAT has diminishing suppression gains beyond $\alpha=0.4$ ($D_f=8.3\%$), followed by a steep retention cost ($D_r=32.9\%$ at 1.2). (3)~\emph{Scaling exponent $\beta$}: EuroSAT forget accuracy falls from 10.9\% to 6.8\% at $\beta=1.0$, and GTSRB from 7.6\% to 5.6\% at $\beta=0.7$, while SVHN rises from 6.8\% to 7.5\% across the sweep. (4)~\emph{Ratio threshold $\lambda$}: EuroSAT's lowest swept forget accuracy occurs around 0.8--1.0. (5)~\emph{Pool size $n$}: Cars moves from $D_f/D_r=14.3/56.9$ at $n=5$ to $25.3/60.0$ at $n=30$. These are test trade-offs; the sweep grids do not contain every jointly selected parameter value.

\section{Discussion}
\label{sec:discussion}

Locked ablations at the selected configurations show complementary failures (Table~\ref{tab:component_ablation}). Removing consensus reduces ImageNet retention to 16.6\% on Cars and 18.5\% on DTD. Removing scaling raises EuroSAT forget accuracy from 6.8\% to 10.9\% and RESISC45 from 15.9\% to 25.2\%; removing SD-ratio gating raises MNIST from 5.4\% to 25.2\%. These results motivate directional agreement, group-wise magnitude control and active-voter filtering. Appendix~\ref{app:chance_distance}'s two-sided chance-distance analysis gives SCULPT the lowest mean on each backbone, complementing suppression without establishing representational removal.

The validation-selected configurations show task-dependent choices (Table~\ref{tab:optimal_hyperparams}). Cars, DTD, and SUN397 select $r\ge0.8$, whereas EuroSAT selects $r\le0.6$. Cars disables inverse-norm scaling on all backbones; EuroSAT and GTSRB use scaling on B/16 and L/14 but $\beta=0$ on B/32. DTD B/32 disables both scaling and ratio filtering of nonzero updates ($\beta=\lambda=0$). Representation geometry offers an interpretation of the patterns, but SCULPT does not explicitly infer task geometry.

Given a pool, gradient-free merging costs $O(n d)$ per configuration; selection uses forget/retain validation with optional L/14 group refinement. Deployment keeps the base architecture: one encoder, without the pool or calibration data. We reuse NegMerge's released pool; constructing a comparable pool requires approximately 30 fine-tuning runs. Reuse does not equalize tuning budgets (Appendix~\ref{app:search_budget}). Appendix~\ref{app:operating_assumptions} compares sparse task-vector construction and unlearning using gradients or parameter statistics; comparisons under common data access and model-selection rules remain open.

On ViT-B/32, Cars retention is 56.9\% with five checkpoints and 60.0\% with 30 (Appendix~\ref{app:nmodels}). Reduced trajectory sensitivity may contribute, but these test values establish neither calibration feasibility nor a variance-reduction mechanism.

\section{Conclusion}
\label{sec:conclusion}


We introduced \textbf{SCULPT}, a selective consensus unlearning framework combining signal-to-deviation gating, active-pool sign voting, and inverse-norm layer scaling. These controls address task-dependent failures of task-vector subtraction with gradient-free editing given checkpoints. Across ViT-B/32, ViT-B/16, and ViT-L/14 on eight visual domains, SCULPT achieves lower forget accuracy than every listed merging baseline in 20 of 24 settings while maintaining competitive ImageNet retention.

\textbf{Future Directions and Limitations.} We measure fixed-head domain classification suppression, not individual deletion or complete knowledge removal. Frozen-feature probes, recovery experiments, and a retraining oracle are absent. These tests would help assess whether target information remains accessible. Missing multi-seed uncertainty and complete baseline tuning counts limit interpretation of small margins. Controlled comparisons with TaLoS and broader post-hoc CLIP unlearning methods are not included. Future work could evaluate selected-class removal, leave-one-out references, and multimodal editing.

\section*{Acknowledgments}
Díaz acknowledges TSI-100927-2023-1 Project (Transformation and Resilience Plan from the EU NextGen through the Ministry for Digital Transformation and the Civil Service), Google Research Scholar and Grants PID2023-149128NB-I00 and PID2023-150070NB-I00 funded by MICIU/AEI /10.13039/501100011033 and by ERDF, EU.

\smallskip
\noindent The work has been partially supported by the funding of the EMJM master’s program in Engineering of Data-Intensive Intelligent Software Systems (EDISS), issued by the European Union’s Education, Audiovisual and Culture Executive Agency (project 101238940).

\bibliographystyle{unsrtnat}
\bibliography{egbib}

\clearpage
\appendix
\section*{Supplementary Material}
\suppressfloats[t]
\section{Radar Comparison of Benchmark Results}
\label{app:benchmark_radar}

\begin{figure}[!ht]
\centering
\resizebox{0.95\textwidth}{!}{\input{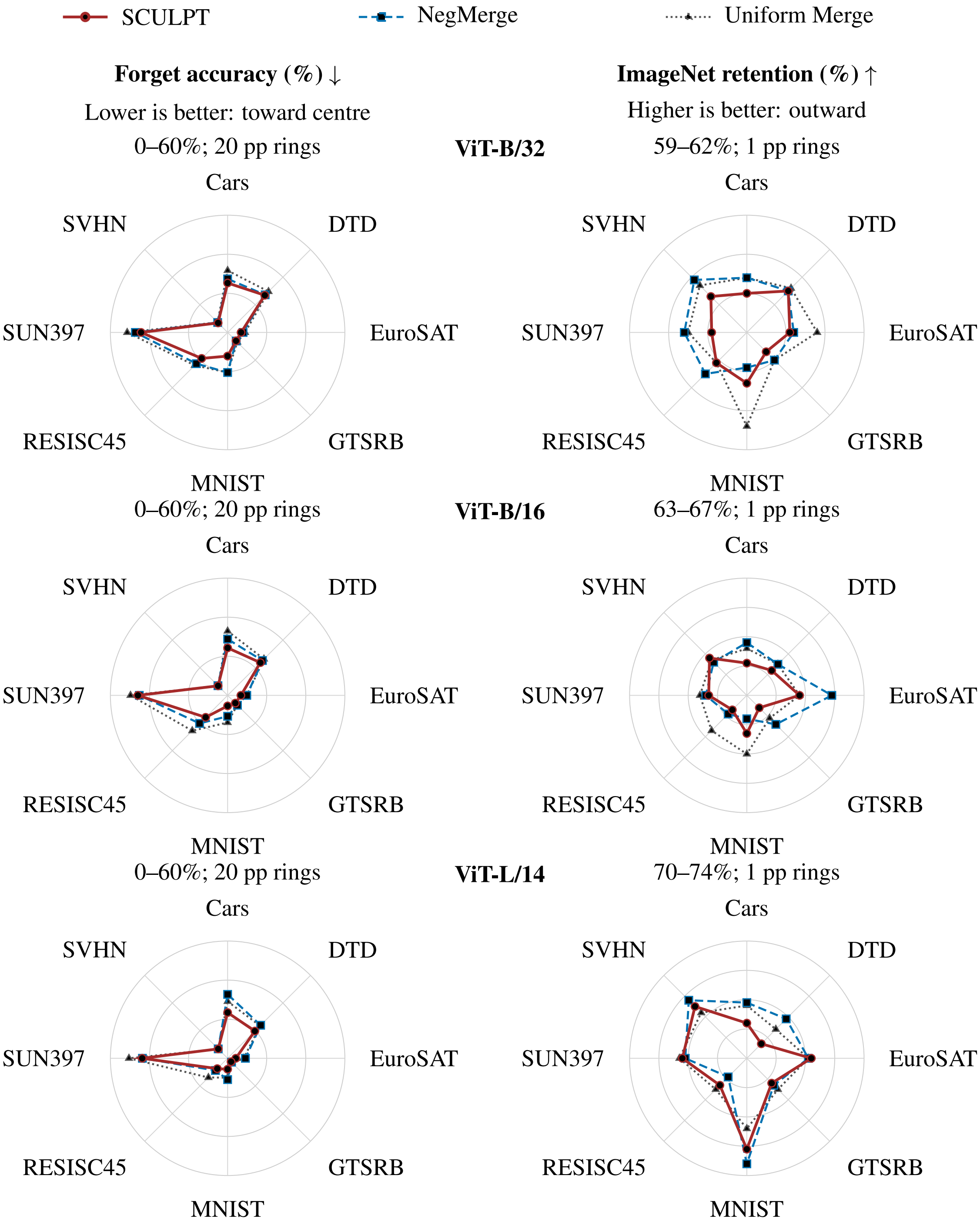}}
\caption{Radar view of Table~\ref{tab:task_arithmetic}. The same three methods are selected by lowest mean forget accuracy across all 24 settings, rather than a joint forgetting--retention ranking. Values are raw percentages. Retention axes are truncated, with centres at 59\%, 63\%, and 70\%; compare methods within each panel. These selected test operating points use unequal search budgets and do not establish calibration feasibility.}
\label{fig:table1_radar}
\end{figure}

\clearpage
\section{Implementation Details}
\label{app:hyperparams}

\subsection{Filtering and Voting Example}
\label{app:visual_guide}

\begin{figure}[!ht]
\centering
\includegraphics[width=\textwidth]{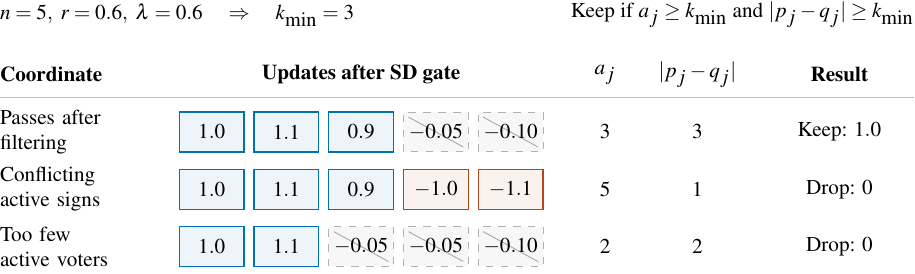}
\caption{Illustrative coordinates under the SD gate (Eq.~\eqref{eq:ratio}) and signed-margin rule (Eqs.~\eqref{eq:sign_maj}--\eqref{eq:merge}), before density relaxation. Crossed tiles are gated out. Filtering rescues the first coordinate; active sign conflict rejects the second, and too few active voters reject the third. Results are merged coordinate values.}
\label{fig:appendix_filtering}
\end{figure}

\subsection{Selected Hyperparameters}

Table~\ref{tab:optimal_hyperparams} reports configurations selected by the two-phase coarse-to-fine search for CLIP ViT-B/32, ViT-B/16, and ViT-L/14. It lists consensus ratio $r$, inverse-norm exponent $\beta$, SD-ratio threshold $\lambda$, global strength $\alpha$, and voting regime. Coarse random search is followed by local refinement, allowing intermediate values such as MNIST B/16's $\beta=0.2$. Selection uses the backbone-specific ImageNet calibration thresholds: $0.95\times66.66=63.327\%$ for B/32, $0.95\times69.32=65.854\%$ for B/16, and $0.95\times77.32=73.454\%$ for L/14. These thresholds define the validation model-selection criterion; test retention is evaluated separately. The table reports global editing strengths, which also initialize optional block-wise refinement.

\begin{table}[htbp]
\centering
\caption{Validation-selected hyperparameters. $r$: consensus ratio; $\beta$: inverse-norm exponent; $\lambda$: SD-ratio threshold; $\alpha$: global strength (initialization when block-wise refinement is used). `Majority' denotes signed-margin voting $|p_j-q_j|\ge k_{\min}$ (Eq.~\eqref{eq:sign_maj}), not a simple majority count. At $r=1$, signed-margin and unanimous voting are equivalent before density relaxation.}
\label{tab:optimal_hyperparams}
\resizebox{\textwidth}{!}{
\begin{tabular}{l ccccc c ccccc c ccccc}
\toprule
 & \multicolumn{5}{c}{\textbf{ViT-B/32}} & & \multicolumn{5}{c}{\textbf{ViT-B/16}} & & \multicolumn{5}{c}{\textbf{ViT-L/14}} \\
\cmidrule{2-6} \cmidrule{8-12} \cmidrule{14-18}
Dataset & $r$ & $\beta$ & $\lambda$ & $\alpha$ & Sign Regime & & $r$ & $\beta$ & $\lambda$ & $\alpha$ & Sign Regime & & $r$ & $\beta$ & $\lambda$ & $\alpha$ & Sign Regime \\
\midrule
Cars & $1.0$ & $0.0$ & $0.6$ & $1.20$ & \textrm{Majority} & & $1.0$ & $0.0$ & $1.0$ & $1.14$ & \textrm{Majority} & & $0.8$ & $0.0$ & $0.6$ & $1.12$ & \textrm{Majority} \\
DTD & $1.0$ & $0.0$ & $0.0$ & $0.85$ & \textrm{Majority} & & $1.0$ & $0.0$ & $1.0$ & $1.06$ & \textrm{Unanimous} & & $0.8$ & $0.5$ & $1.0$ & $1.0$ & \textrm{Majority} \\
EuroSAT & $0.6$ & $0.0$ & $1.0$ & $0.50$ & \textrm{Unanimous} & & $0.6$ & $1.0$ & $0.6$ & $0.30$ & \textrm{Majority} & & $0.2$ & $1.0$ & $1.0$ & $0.48$ & \textrm{Majority} \\
GTSRB & $1.0$ & $0.0$ & $0.6$ & $0.42$ & \textrm{Unanimous} & & $0.6$ & $0.7$ & $0.4$ & $0.45$ & \textrm{Majority} & & $0.6$ & $0.7$ & $0.4$ & $0.8$ & \textrm{Majority} \\
MNIST & $0.8$ & $0.0$ & $0.4$ & $0.40$ & \textrm{Majority} & & $0.6$ & $0.2$ & $0.6$ & $0.38$ & \textrm{Unanimous} & & $0.8$ & $0.0$ & $0.4$ & $0.58$ & \textrm{Majority} \\
RESISC45 & $1.0$ & $0.3$ & $0.8$ & $0.82$ & \textrm{Unanimous} & & $1.0$ & $0.3$ & $0.6$ & $0.90$ & \textrm{Majority} & & $1.0$ & $0.0$ & $1.2$ & $1.12$ & \textrm{Unanimous} \\
SUN397 & $1.0$ & $0.0$ & $0.6$ & $0.95$ & \textrm{Majority} & & $1.0$ & $0.0$ & $1.2$ & $0.82$ & \textrm{Unanimous} & & $1.0$ & $0.0$ & $1.2$ & $1.4$ & \textrm{Unanimous} \\
SVHN & $0.2$ & $0.7$ & $0.4$ & $0.45$ & \textrm{Unanimous} & & $0.8$ & $0.5$ & $0.6$ & $0.50$ & \textrm{Unanimous} & & $1.0$ & $0.0$ & $1.0$ & $1.08$ & \textrm{Unanimous} \\
\bottomrule
\end{tabular}
}
\end{table}

\section{Sensitivity to Model Pool Size}
\label{app:nmodels}

\begin{table}[!t]
\centering
\caption{Pool-size sensitivity on ViT-B/32. Values for $n<30$ are means across three random subsampling trials; $n=30$ uses the full pool. Smaller pools often lower both forget and test retain accuracy. Test values alone do not establish calibration feasibility or the mechanism behind these changes.}
\label{tab:nmodels_ablation}
\resizebox{\textwidth}{!}{%
\begin{tabular}{c cc cc cc cc cc cc cc cc}
\toprule
 & \multicolumn{2}{c}{Cars} & \multicolumn{2}{c}{DTD} & \multicolumn{2}{c}{EuroSAT} & \multicolumn{2}{c}{GTSRB} & \multicolumn{2}{c}{MNIST} & \multicolumn{2}{c}{RESISC45} & \multicolumn{2}{c}{SUN397} & \multicolumn{2}{c}{SVHN} \\
\cmidrule(lr){2-3}\cmidrule(lr){4-5}\cmidrule(lr){6-7}\cmidrule(lr){8-9}\cmidrule(lr){10-11}\cmidrule(lr){12-13}\cmidrule(lr){14-15}\cmidrule(lr){16-17}
$n$ & $D_f(\downarrow)$ & $D_r(\uparrow)$ & $D_f(\downarrow)$ & $D_r(\uparrow)$ & $D_f(\downarrow)$ & $D_r(\uparrow)$ & $D_f(\downarrow)$ & $D_r(\uparrow)$ & $D_f(\downarrow)$ & $D_r(\uparrow)$ & $D_f(\downarrow)$ & $D_r(\uparrow)$ & $D_f(\downarrow)$ & $D_r(\uparrow)$ & $D_f(\downarrow)$ & $D_r(\uparrow)$ \\
\midrule
30 & 25.3 & 60.0 & 26.9 & \textbf{60.5} & 6.9 & \textbf{60.1} & \textbf{6.1} & \textbf{59.7} & 12.1 & \textbf{60.3} & 18.8 & 60.1 & 44.3 & \textbf{59.9} & 6.9 & \textbf{60.3} \\
25 & 23.5 & 59.6 & 26.3 & 60.3 & 6.9 & \textbf{60.1} & 6.7 & 59.2 & 12.1 & 60.2 & 22.1 & \textbf{60.7} & 43.0 & 59.4 & 6.9 & 60.2 \\
20 & 21.0 & 59.1 & 25.5 & 60.0 & \textbf{6.8} & \textbf{60.1} & 7.3 & 59.4 & 11.8 & 60.1 & 19.6 & 60.3 & 41.4 & 58.5 & \textbf{6.8} & 60.1 \\
15 & 26.6 & \textbf{60.3} & 24.3 & 59.3 & 7.3 & \textbf{60.1} & 6.5 & 59.6 & 12.0 & 60.0 & 16.1 & 59.4 & 42.9 & 59.2 & \textbf{6.8} & 59.8 \\
10 & 22.8 & 59.4 & 23.0 & 58.7 & 7.1 & 60.0 & 6.3 & 59.0 & \textbf{11.0} & 59.7 & 21.4 & 60.6 & \textbf{39.6} & 57.2 & 6.9 & 59.5 \\
5  & \textbf{14.3} & 56.9 & \textbf{20.7} & 56.5 & 7.6 & 60.0 & 7.6 & 59.3 & 11.2 & 58.9 & \textbf{14.2} & 58.8 & 41.7 & 58.2 & \textbf{6.8} & 59.1 \\
\bottomrule
\end{tabular}
}
\end{table}

Table~\ref{tab:nmodels_ablation} details the effect of model pool size $n \in \{5, 10, 15, 20, 25, 30\}$ on forget ($D_f\downarrow$) and retain ($D_r\uparrow$) accuracy for ViT-B/32 across all eight benchmark datasets ($n < 30$ values are means over three random trials). In constrained visual concept unlearning, the unlearning objective is formally defined as minimizing target forget accuracy subject to the validation retention floor.

Changing $n$ shifts the reported test operating point. Cars forget accuracy falls from 25.3\% at $n=30$ to 14.3\% at $n=5$, with retention falling from 60.0\% to 56.9\%; DTD similarly moves from $26.9/60.5$ to $20.7/56.5$. EuroSAT, GTSRB, MNIST, and SVHN have forget-accuracy ranges of at most 1.5 percentage points, although retention also changes. RESISC45 forget accuracy ranges from 14.2\% to 22.1\%; the full-pool retain value is 60.1\%. The table does not identify the cause of these task differences or provide calibration values for each subsample.

\textbf{Variance-Reduction Hypothesis.} Larger pools may reduce sensitivity to individual fine-tuning trajectories, potentially contributing to higher test retention on some tasks. We do not measure update-noise distributions or establish Gaussian fluctuations, independence, or cancellation in the nonlinear filtering and voting procedure. The reported means therefore support a pool-size trade-off, not a demonstrated variance-reduction mechanism.

\section{Hyperparameter Sensitivity Sweeps}
\label{app:sensitivity}

We report one-dimensional sweeps on representative datasets using ViT-B/32 and ViT-B/16. Each sweep varies one parameter, holding all non-swept parameters and the voting regime at the corresponding full configuration in Table~\ref{tab:optimal_hyperparams}. The grids do not contain every selected parameter value. All reported $D_r$ values are test accuracies, not calibration feasibility indicators.

\begin{figure}[!htb]
\centering
\includegraphics[width=\textwidth]{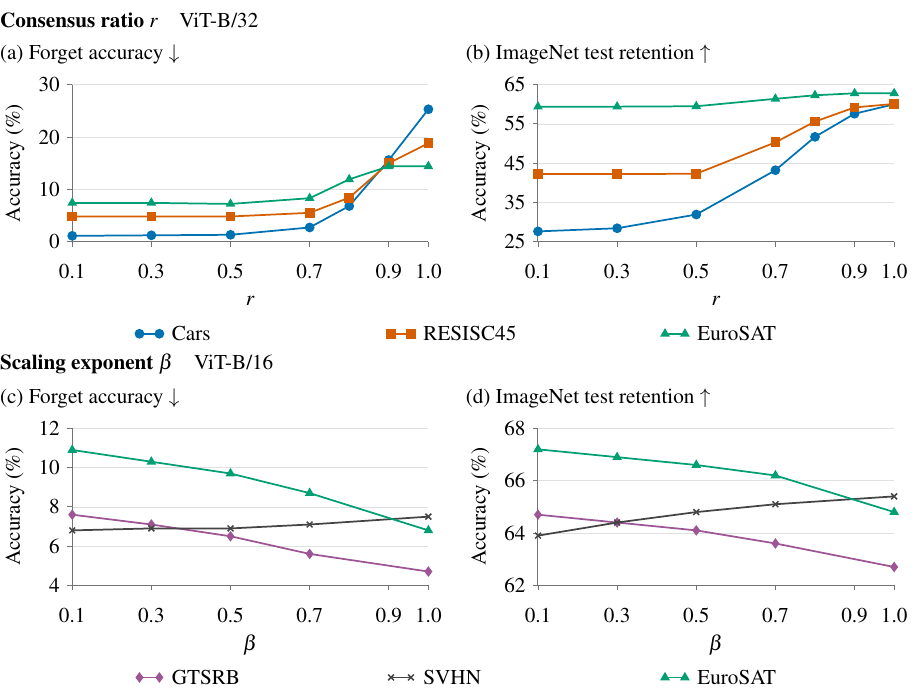}
\caption{Fixed-background test sweeps from Tables~\ref{tab:sweep_ratio} and~\ref{tab:sweep_beta}. Increasing $r$ raises both accuracies on Cars and RESISC45. Increasing $\beta$ lowers both on EuroSAT/GTSRB and raises both on SVHN. Markers show every reported point; segments guide the eye. Axis ranges differ between rows. Test retention does not establish calibration feasibility, and target-accuracy suppression does not establish knowledge removal.}
\label{fig:appendix_sensitivity}
\end{figure}

Figure~\ref{fig:appendix_sensitivity} provides a visual overview of the consensus and scaling sweeps; the tables below give the complete numerical grids.

\subsection{Sensitivity to Negation Coefficient $\alpha$}
Table~\ref{tab:sweep_alpha} varies $\alpha$ from 0 to 1.2 on ViT-B/32. Cars shows an approximately linear fall in forget accuracy. EuroSAT falls from 44.3\% at $\alpha=0$ to 8.3\% at 0.4; further suppression has diminishing returns and a much larger retention cost, reaching $D_f/D_r=5.8/44.9$ at 1.0. EuroSAT's selected $\alpha=0.50$ lies between the tabulated values 0.4 and 0.6; Table~\ref{tab:task_arithmetic} reports $D_f/D_r=6.9/60.1$ at that strength.

\begin{table}[htbp]
\centering
\caption{Sensitivity to $\alpha$ on ViT-B/32. Cars shows an approximately linear forget-accuracy decrease; EuroSAT shows diminishing returns with a steep test-retention cost beyond $\alpha=0.4$.}

\label{tab:sweep_alpha}
\small
\begin{tabular}{r cc cc cc}
\toprule
& \multicolumn{2}{c}{Cars} & \multicolumn{2}{c}{RESISC45} & \multicolumn{2}{c}{EuroSAT} \\
\cmidrule(lr){2-3}\cmidrule(lr){4-5}\cmidrule(lr){6-7}
$\alpha$ & $D_f(\downarrow)$ & $D_r(\uparrow)$ & $D_f(\downarrow)$ & $D_r(\uparrow)$ & $D_f(\downarrow)$ & $D_r(\uparrow)$ \\
\midrule
0.0 & 59.6 & \textbf{63.3} & 60.3 & \textbf{63.3} & 44.3 & \textbf{63.3} \\
0.2 & 53.0 & 63.2 & 48.8 & 63.0 & 16.7 & 62.8 \\
0.4 & 47.4 & 62.9 & 37.1 & 62.4 & 8.3  & 61.4 \\
0.6 & 41.7 & 62.5 & 27.4 & 61.5 & 7.2  & 58.6 \\
0.8 & 36.0 & 61.9 & 19.5 & 60.2 & 6.9  & 53.4 \\
1.0 & 30.5 & 61.1 & 13.4 & 58.6 & \textbf{5.8}  & 44.9 \\
1.2 & \textbf{25.3} & 60.0 & \textbf{9.5}  & 56.6 & 5.9  & 32.9 \\
\bottomrule
\end{tabular}
\end{table}

\subsection{Sensitivity to Consensus Ratio $r$}
Table~\ref{tab:sweep_ratio} documents sensitivity to the consensus ratio $r \in [0.1, 1.0]$ on ViT-B/32. In this sweep, $r\le0.5$ yields ImageNet retain accuracies of 27.6--31.9\% on Cars and 42.2--42.3\% on RESISC45, compared with 60.0\% and 60.1\% at $r=1.0$. These losses illustrate the importance of consensus at the fixed background configuration; the table does not establish their geometric cause.

\begin{table}[htbp]
\centering
\caption{Sensitivity to consensus ratio $r$ on ViT-B/32. Low consensus ($r\le0.5$) gives substantially lower ImageNet retention on Cars and RESISC45 than $r=1.0$ in this sweep.}
\label{tab:sweep_ratio}
\small
\begin{tabular}{r cc cc cc}
\toprule
& \multicolumn{2}{c}{Cars} & \multicolumn{2}{c}{RESISC45} & \multicolumn{2}{c}{EuroSAT} \\
\cmidrule(lr){2-3}\cmidrule(lr){4-5}\cmidrule(lr){6-7}
$r$ & $D_f(\downarrow)$ & $D_r(\uparrow)$ & $D_f(\downarrow)$ & $D_r(\uparrow)$ & $D_f(\downarrow)$ & $D_r(\uparrow)$ \\
\midrule
0.1 & \textbf{1.1} & 27.6 & \textbf{4.8} & 42.2 & 7.4 & 59.4 \\
0.3 & 1.2 & 28.4 & \textbf{4.8} & 42.2 & 7.4 & 59.4 \\
0.5 & 1.3 & 31.9 & \textbf{4.8} & 42.3 & \textbf{7.2} & 59.5 \\
0.7 & 2.7 & 43.2 & 5.5 & 50.3 & 8.3 & 61.4 \\
0.8 & 6.8 & 51.7 & 8.4 & 55.6 & 11.9 & 62.3 \\
0.9 & 15.6 & 57.6 & 15.0 & 59.2 & 14.4 & \textbf{62.8} \\
1.0 & 25.3 & \textbf{60.0} & 18.8 & \textbf{60.1} & 14.4 & \textbf{62.8} \\
\bottomrule
\end{tabular}
\end{table}

\subsection{Sensitivity to Signal-to-Deviation (SD) Ratio Threshold $\lambda$}
Table~\ref{tab:sweep_lambda} varies $\lambda\in[0,2]$ on ViT-B/32. EuroSAT's lowest forget accuracy occurs at 0.8--1.0: $D_f/D_r=6.8/60.3$ at 0.8 and $6.9/60.1$ at 1.0, versus $14.6/62.8$ without ratio filtering of nonzero updates. Joint search selected 1.0 using calibration data. The reported test pairs do not show that 0.8 failed calibration, and candidate-level calibration values are unavailable here.
\begin{table}[htbp]
\centering
\caption{Sensitivity to ratio threshold $\lambda\in[0,2]$ on ViT-B/32. EuroSAT has its lowest swept forget accuracy at 0.8; Cars shows a non-monotonic test trade-off as the active voter pool changes.}
\label{tab:sweep_lambda}
\small
\begin{tabular}{r cc cc cc}
\toprule
& \multicolumn{2}{c}{Cars} & \multicolumn{2}{c}{RESISC45} & \multicolumn{2}{c}{EuroSAT} \\
\cmidrule(lr){2-3}\cmidrule(lr){4-5}\cmidrule(lr){6-7}
$\lambda$ & $D_f(\downarrow)$ & $D_r(\uparrow)$ & $D_f(\downarrow)$ & $D_r(\uparrow)$ & $D_f(\downarrow)$ & $D_r(\uparrow)$ \\
\midrule
0.0 & \textbf{17.4} & 58.2 & \textbf{14.7} & 59.0 & 14.6 & \textbf{62.8} \\
0.4 & 27.7 & \textbf{60.6} & 16.9 & 59.7 & 10.3 & 61.9 \\
0.6 & 25.3 & 60.0 & 20.4 & 60.4 & 7.4  & 61.3 \\
0.8 & 23.9 & 59.8 & 18.8 & 60.1 & \textbf{6.8}  & 60.3 \\
1.0 & 27.3 & 60.5 & 21.8 & \textbf{60.7} & 6.9  & 60.1 \\
1.4 & 23.9 & 59.7 & 18.4 & 60.0 & 7.3  & 60.8 \\
2.0 & 26.8 & 60.4 & 21.2 & 60.6 & 10.1 & 61.9 \\
\bottomrule
\end{tabular}
\end{table}

\subsection{Sensitivity to Layer Scaling Exponent $\beta$}
Table~\ref{tab:sweep_beta} varies $\beta\in[0.1,1.0]$ on ViT-B/16. Increasing it lowers forget accuracy on EuroSAT and GTSRB while reducing test retention, but raises both values on SVHN. This supports task-dependent scaling choices without directly establishing feature depth or a depth-attenuation mechanism.

\begin{table}[!htb]
\centering
\caption{Sensitivity to scaling exponent $\beta \in [0.1, 1.0]$ on ViT-B/16. Increasing $\beta$ lowers forget accuracy and ImageNet retention on EuroSAT and GTSRB, while increasing both on SVHN.}
\label{tab:sweep_beta}
\small
\begin{tabular}{r cc cc cc}
\toprule
& \multicolumn{2}{c}{GTSRB} & \multicolumn{2}{c}{SVHN} & \multicolumn{2}{c}{EuroSAT} \\
\cmidrule(lr){2-3}\cmidrule(lr){4-5}\cmidrule(lr){6-7}
$\beta$ & $D_f(\downarrow)$ & $D_r(\uparrow)$ & $D_f(\downarrow)$ & $D_r(\uparrow)$ & $D_f(\downarrow)$ & $D_r(\uparrow)$ \\
\midrule
0.1 & 7.6 & \textbf{64.7} & \textbf{6.8} & 63.9 & 10.9 & \textbf{67.2} \\
0.3 & 7.1 & 64.4 & 6.9 & 64.4 & 10.3 & 66.9 \\
0.5 & 6.5 & 64.1 & 6.9 & 64.8 & 9.7  & 66.6 \\
0.7 & 5.6 & 63.6 & 7.1 & 65.1 & 8.7  & 66.2 \\
1.0 & \textbf{4.7} & 62.7 & 7.5 & \textbf{65.4} & \textbf{6.8} & 64.8 \\
\bottomrule
\end{tabular}
\end{table}


\section{Descriptive Distance to Uniform Chance}
\label{app:chance_distance}

To complement the one-sided objective $\min D_f$, we compute mean absolute distance to uniform-chance accuracy from the rounded test values in Table~\ref{tab:task_arithmetic}:
\begin{equation}
\Delta_{\mathrm{chance}}=\frac{1}{8}\sum_{t=1}^{8}
\left|D_{f,t}-\frac{100}{C_t}\right|.
\label{eq:chance_distance}
\end{equation}
Here $D_{f,t}$ is percentage accuracy, $C_t$ is the number of classes, and the result is in percentage points. In table order, the class counts are Cars 196, DTD 47, EuroSAT 10, GTSRB 43, MNIST 10, RESISC45 45, SUN397 397, and SVHN 10~\cite{krause2013cars,cimpoi2014dtd,helber2019eurosat,stallkamp2011gtsrb,lecun1998mnist,cheng2017resisc,xiao2016sun,netzer2011svhn}.

\begin{table}[htbp]
\centering
\caption{Deviations from uniform-chance accuracy, in percentage points, computed from rounded Table~\ref{tab:task_arithmetic} values. (a) Signed deviations on the three 10-class benchmarks: negative means below chance, not better unlearning. (b) Mean absolute distance across eight datasets: smaller means closer to uniform chance, not necessarily to a retrained model.}
\label{tab:chance_distance}
\begin{tabular}{llrrr}
\toprule
\multicolumn{5}{c}{(a) Signed deviation $D_f-100/C$} \\
\midrule
Backbone & Method & EuroSAT & MNIST & SVHN \\
\midrule
ViT-B/32 & Task Arithmetic & $+0.4$ & $+11.2$ & $-2.4$ \\
ViT-B/32 & NegMerge & $-2.1$ & $+10.5$ & $-2.8$ \\
ViT-B/32 & SCULPT & $-3.1$ & $+2.1$ & $-3.1$ \\
\midrule
ViT-B/16 & Task Arithmetic & $-2.4$ & $-1.1$ & $-3.1$ \\
ViT-B/16 & NegMerge & $-0.2$ & $+0.7$ & $-3.0$ \\
ViT-B/16 & SCULPT & $-3.2$ & $-4.6$ & $-3.1$ \\
\midrule
ViT-L/14 & Task Arithmetic & $-4.6$ & $+0.3$ & $-3.3$ \\
ViT-L/14 & NegMerge & $-0.9$ & $+0.9$ & $-3.2$ \\
ViT-L/14 & SCULPT & $-5.8$ & $-4.4$ & $-3.2$ \\
\bottomrule
\end{tabular}
\par\medskip
\begin{tabular}{lrrr}
\toprule
\multicolumn{4}{c}{(b) Mean absolute distance across eight datasets} \\
\midrule
Method & ViT-B/32 & ViT-B/16 & ViT-L/14 \\
\midrule
Task Arithmetic & 19.55 & 17.61 & 16.46 \\
Uniform Merge & 18.80 & 17.66 & 14.73 \\
Greedy Merge & 19.48 & 17.47 & 14.55 \\
TIES-Merging & 22.16 & 19.92 & 19.03 \\
MagMax & 20.73 & 20.60 & 17.88 \\
NegMerge & 17.32 & 15.38 & 13.67 \\
SCULPT & 15.28 & 14.86 & 12.85 \\
\bottomrule
\end{tabular}
\end{table}

SCULPT has the smallest mean absolute distance to uniform chance on all three backbones. At individual operating points, it is strictly closest in 14 of 24 settings and tied closest in one additional setting. Moving farther below chance increases this distance even as it improves $\min D_f$. These comparisons are descriptive and do not establish similarity to a retrained model.

The EuroSAT ViT-B/16 scaling ablation illustrates the distinction. Full SCULPT reaches $D_f=6.8\%$, while No Scaling reaches $10.9\%$ (Table~\ref{tab:component_ablation}). Full SCULPT provides stronger suppression under $\min D_f$, but their absolute distances from 10\% chance are 3.2 and 0.9 percentage points, respectively. Stronger suppression and closeness to chance are different criteria; neither establishes absent target information.

Across all reported methods and backbones, SVHN accuracy is 0.7--3.3 percentage points below uniform chance. Below-chance behavior is therefore not unique to SCULPT; the table does not identify its cause. SCULPT is below chance in eight settings, all on EuroSAT, MNIST, and SVHN, by 3.1--5.8 points. This is an observed range, not a theoretical bound.

Each dataset receives equal weight, but Cars, DTD, RESISC45, and SUN397 contribute approximately 90.1\% of SCULPT B/32's absolute-deviation sum. Consequently, the aggregate can obscure below-chance behavior, which panel (a) reports explicitly. Uniform chance is neither an empirical retraining oracle nor a test of feature decodability; a model can generalize above chance without training on the particular forget examples. These test-point comparisons also do not establish matched-retention performance.

\section{Documented Configuration-Search Budget}
\label{app:search_budget}

Table~\ref{tab:search_budget} distinguishes documented baseline protocols and their unlearning adaptations from author-reported SCULPT search budgets. Reusing NegMerge's released checkpoint pool does not equalize model-selection effort.

\begin{table}[!htbp]
\centering
\small
\caption{Documented baseline search requirements and author-reported SCULPT budgets. (a) Original protocols and unlearning adaptations; unspecified counts are not zero cost. (b) Aggregate means for eight final dataset runs per backbone, covering coarse strength search, fine strength search and group refinement where used.}
\label{tab:search_budget}
\begin{tabular}{p{0.24\textwidth}p{0.66\textwidth}}
\toprule
\multicolumn{2}{c}{(a) Documented baseline search requirements} \\
\midrule
Method & Original protocol and unlearning adaptation \\
\midrule
Task Arithmetic & Original 21 coefficients $0,0.05,\ldots,1$ with a 95\% control rule~\cite[Appendix~B.1]{ilharco2023taskarithmetic}; NegMerge's evaluation additionally selects checkpoints~\cite[Section~3.3]{kim2024negmerge}. \\
Uniform Merge & Fixed averaging~\cite[Section~2]{wortsman2022model}; upstream checkpoint construction differs from subsequent unlearning-strength selection~\cite[Section~4.1]{kim2024negmerge}. \\
Greedy Merge & Validation-based checkpoint selection~\cite[Recipe~1]{wortsman2022model}; NegMerge uses retain-set loss~\cite[Section~4.1]{kim2024negmerge}. Realized total counts are unspecified. \\
TIES-Merging & Trimming and scaling controls; the original recipe-development grid~\cite[Appendix~C.4]{yadav2024ties} concerns another setting, not the CLIP unlearning budget. \\
MagMax & Maximum-magnitude merging; original fixed scaling and sensitivity results~\cite[Section~6, Figure~9]{marczak2024magmax} do not establish the unlearning adaptation's budget. \\
NegMerge & The 20-strength cost analysis~\cite[Section~3.3]{kim2024negmerge} differs from the released 21-point grid including zero; neither gives recovered per-run counts. \\
\bottomrule
\end{tabular}
\par\medskip
\begin{tabular}{lrrr}
\toprule
\multicolumn{4}{c}{(b) Author-reported final search budgets} \\
\midrule
Backbone & \shortstack{Final dataset\\runs} & \shortstack{Mean merge\\configurations} & \shortstack{Mean reported validation\\candidate evaluations} \\
\midrule
ViT-B/32 & 8 & 71 & 1,504 \\
ViT-B/16 & 8 & 70.75 & 2,893 \\
ViT-L/14 & 8 & 70.125 & 5,610 \\
\bottomrule
\end{tabular}
\end{table}

One validation candidate evaluation measures forget and retain accuracy for one edit. The complete count for run $t$ is
\[
V_t=N_{\mathrm{coarse},t}+N_{\mathrm{fine},t}+N_{\mathrm{group},t}.
\]
This convention counts repeated executions, excludes duplicated log text and test reporting, and separates failed or incomplete runs. Panel~(b) contains author-reported aggregate summaries. Realized baseline evaluation counts are not reported, preventing a comparison of tuning effort under common accounting.

The released default $\lambda$ grid is $\{0.4,0.6,0.8,1.0,1.2\}$; reported settings span $[0,1.2]$. Nominal $K=80$ includes 52 initial and 28 local slots before deduplication. These defaults do not reconstruct historical runs.

NegMerge's released evaluator defaults to 21 coefficients over $[0,1]$, including zero (\url{https://github.com/naver-ai/negmerge}). Inspected SCULPT coarse grids contain 21/41 points over $[0,1]$ on B/32/B/16 and 81 over $[0,2]$ on L/14; zero is skipped. Fine search uses 0.02 steps around the coarse optimum; optional group refinement follows Section~\ref{sec:method}. Skipped configurations and additional search phases affect total cost. These settings describe available implementations and do not reconstruct every historical run. End-to-end timings are not reported.

SCULPT searches additional merge parameters beyond editing strength, coupling the effects of the editing rule and configuration search. The reported operating points therefore do not establish performance at comparable tuning cost. A controlled comparison would use common validation splits and evaluation budgets, followed by test evaluation of the selected edits. The three subsampling trials for $n<30$ in Table~\ref{tab:nmodels_ablation} characterize pool-size variation and do not provide multi-seed uncertainty estimates for Table~\ref{tab:task_arithmetic}.

\section{Operating Assumptions Beyond Merging Baselines}
\label{app:operating_assumptions}

Table~\ref{tab:operating_assumptions} compares operating requirements with three already-cited non-merging approaches; no numerical efficacy or compute comparison is implied.

\begin{table}[htbp]
\centering
\small
\caption{Operating assumptions for the present editing setting and representative non-merging methods. Data used to choose hyperparameters is additional to the update requirements described here.}
\label{tab:operating_assumptions}
\begin{tabular}{p{0.21\textwidth}p{0.29\textwidth}p{0.40\textwidth}}
\toprule
Method & Prerequisite & Update and data requirements \\
\midrule
SCULPT & Shared-base forget-domain checkpoint pool & Weight arithmetic without backward passes after pool construction; forward forget and retain validation for selection. \\
Task Arithmetic / pooling baselines & Fine-tuned checkpoint or pool & Post-hoc weight arithmetic; forward validation for strength selection in the cited evaluation. \\
SalUn~\cite{fan2024salun} (classification) & Trained model and forget data & Forget-loss gradients form a saliency mask; masked optimization uses random labels on forget data and a retain-data loss. \\
SSD~\cite{foster2024fast} & Training-data and forget-data Fisher statistics & Parameter dampening without iterative retraining; computing the statistics requires gradients. Stored training statistics avoid retaining the original training data for later requests. \\
$\ell_1$-sparse fine-tuning~\cite{jia2023model} & Trained model and retain data & Iterative gradient-based fine-tuning on retain data with a sparsity penalty. \\
\bottomrule
\end{tabular}
\end{table}

SCULPT shifts gradient-based work to upstream checkpoint construction rather than eliminating it. SSD is also post-hoc and retrain-free, but uses data-derived importance statistics; SalUn and sparsity-aware fine-tuning optimize weights during unlearning. A numerical comparison would need to specify access to training, forget, retain, and calibration data and account for upstream preparation as well as tuning. We do not claim that the merging baselines represent these broader approaches.

Table~\ref{tab:published_task_negation} places the reported task-negation results in context while separating checkpoint preparation from subtraction and distinguishing nonlinear from explicitly linearized forward models. TaLoS is a sparse fine-tuning method, rather than a post-hoc refinement of an available checkpoint pool.
\clearpage
\begin{table}[!htb]
\centering
\small
\caption{Published task-negation results, separated by evaluated network regime. Entries are average target/control accuracies (\%) across eight domains. Preparation and selection protocols differ across papers; these are not controlled reruns under SCULPT's protocol. SCULPT means are computed from rounded Table~\ref{tab:task_arithmetic} values. NegMerge's row gives source-reported means for the baseline shown by domain in Table~\ref{tab:task_arithmetic}. No SCULPT result is available for explicitly linearized networks.}
\label{tab:published_task_negation}
\begin{tabular}{@{}p{0.12\textwidth}p{0.23\textwidth}p{0.12\textwidth}rrr@{}}
\toprule
\multicolumn{6}{c}{(a) Nonlinear forward models} \\
\midrule
Method & Checkpoint preparation / subtraction & Source & B/32 & B/16 & L/14 \\
\midrule
Non-linear FT & Dense fine-tuning / task-vector negation & TaLoS\newline\cite{iurada2025efficient},\newline Table~2 & 24.04/60.36 & 20.36/64.79 & 20.61/72.72 \\
NegMerge & Attention-frozen, augmentation-varied pool / consensus negation & NegMerge\newline\cite{kim2024negmerge},\newline Table~1 & 20.76/60.36 & 19.24/64.54 & 17.32/72.08 \\
TaLoS & Sensitivity-guided sparse fine-tuning promoting a near-linear regime / negation & TaLoS\newline\cite{iurada2025efficient},\newline Table~2 & 11.03/60.69 & 10.58/66.11 & 10.68/73.63 \\
SCULPT & Available fine-tuned pool / gated consensus, scaling, and negation & Our Table~\ref{tab:task_arithmetic} & 18.41/60.11 & 16.81/64.23 & 14.18/71.80 \\
\midrule
\multicolumn{6}{c}{(b) Explicitly linearized forward models} \\
\midrule
Linearized FT & Explicitly linearized fine-tuning / negation & TaLoS\newline\cite{iurada2025efficient},\newline Table~2 & 11.20/60.74 & 10.97/65.55 & 10.86/72.43 \\
Linearized NegMerge & Linearized checkpoint pool / consensus negation & NegMerge\newline\cite{kim2024negmerge},\newline Table~1, lower block & 8.03/60.58 & 6.60/65.40 & --- \\
\bottomrule
\end{tabular}
\end{table}

TaLoS reports lower mean target accuracy than SCULPT and ordinary-network NegMerge across all three backbones. Its advantage is reported with a different checkpoint-construction procedure, rather than with SCULPT's available pool. Explicitly linearized NegMerge reports lower target accuracy than TaLoS on B/32 and B/16, but neither paper reports a direct comparison between them.

NegMerge freezes attention layers and constructs 30 checkpoints using RandAugment variations, with 30--100 training epochs depending on the dataset~\cite[Appendix~A]{kim2024negmerge}. TaLoS uses sensitivity-selected sparse updates for 2,000 iterations and expands its subtraction-strength search range by $1/(1-k)$, where $k$ is sparsity~\cite[Appendix~A.1]{iurada2025efficient}. These differences may affect the operating points; the available results do not establish the cause of the performance gap.

Table~\ref{tab:published_clip_unlearning} summarizes selected published results for broader post-hoc CLIP unlearning. Panel~(a) uses the CLIP evaluations reported by SLUG, rather than the original SalUn or SSD CIFAR experiments. Panel~(b) distinguishes illustrative cases from dataset averages and retains each source's utility definition.
\clearpage
\FloatBarrier
\begin{table}[!t]
\centering
\small
\caption{Selected published CLIP unlearning results under their original protocols. Panel~(a) shares the SLUG evaluation and includes both reported SalUn learning rates. Panel~(b) identifies each source's forgetting target and utility measurement. These methods require editing operations or checkpoint preparation beyond SCULPT's available-pool weight arithmetic; their results do not form a common leaderboard with Table~\ref{tab:task_arithmetic}. None was rerun in our experiments.}
\label{tab:published_clip_unlearning}
\begin{tabular}{@{}p{0.17\textwidth}p{0.28\textwidth}p{0.12\textwidth}rr@{}}
\toprule
\multicolumn{5}{c}{(a) Identity forgetting under the SLUG protocol} \\
\midrule
Method & Editing requirement & Source & \shortstack{Identity forget\\accuracy (\%)} & \shortstack{ImageNet\\accuracy (\%)} \\
\midrule
SLUG & Gradient-derived single-layer edit & SLUG~\cite{cai2025slug}, Table~1 & 0.00 & 59.96 \\
SalUn, $10^{-6}$ & Saliency-guided gradient optimization & SLUG~\cite{cai2025slug}, Table~1 & 0.00 & 55.45 \\
SalUn, $10^{-7}$ & Saliency-guided gradient optimization & SLUG~\cite{cai2025slug}, Table~1 & 3.33 & 60.26 \\
SSD & Fisher-statistic parameter dampening & SLUG~\cite{cai2025slug}, Table~1 & 0.00 & 51.84 \\
\bottomrule
\end{tabular}
\par\medskip
\begin{tabular}{@{}p{0.19\textwidth}p{0.34\textwidth}p{0.18\textwidth}p{0.19\textwidth}@{}}
\toprule
\multicolumn{4}{c}{(b) Other published protocols} \\
\midrule
Method & Setting and editing requirement & Forgetting result & Utility\newline measurement \\
\midrule
Synthetic-sample class unlearning~\cite{kravets2025zeroshot}, supplementary Table~17 & ViT-B/16; gradient editing using synthetic images; mean over three single-class Cars forgetting cases & Target-class accuracy: $59.5\to15.9\%$ & Other Cars classes: $65.6\to64.2\%$ \\
Targeted subgroup forgetting~\cite{zhang2025targeted}, Table~1 & One illustrative RN50 marmoset case; gradient forgetting/reminding followed by model souping & Target accuracy:\newline 0.0\% & Other monkey subgroups: 50.2\%; ImageNet overall: 54.5\% \\
CLIPErase~\cite{yang2025cliperase}, Table~2 & CIFAR-100 zero-shot prediction; association-based gradient optimization & Forget accuracy:\newline 0.00\% & Retained-set accuracy: 90.99\% \\
DIET~\cite{kunananthaseelan2026diet}, Table~1 & Selected concepts across four datasets; vision-encoder LoRA optimization without retained images & Mean forget accuracy: 8.06\% & Mean dataset test accuracy: 69.04\% \\
\bottomrule
\end{tabular}
\end{table}

Subgroup values are raw accuracies, not normalized ratios. DIET reports dataset test accuracy, not ImageNet or retain-only accuracy. The cited CLIPErase and DIET tables do not specify the backbones.

These studies demonstrate broader post-hoc CLIP unlearning. SCULPT edits the pretrained model using NegMerge's released fine-tuned pool and no backward passes, motivating Table~\ref{tab:task_arithmetic}'s task-negation comparison. Controlled comparisons with gradient-based and statistic-based methods remain unresolved.

\end{document}


\noindent
\begingroup%
\definecolor{sculptpositive}{HTML}{0072B2}%
\definecolor{sculptnegative}{HTML}{B34A16}%
\begin{tikzpicture}[x=1pt,y=1pt,font=\fontsize{8.5}{10}\selectfont,
  every node/.style={inner sep=0pt,outer sep=0pt}]
  \path[use as bounding box] (0,0) rectangle (367,108);
  \node[anchor=west] at (0,102) {$n=5,\ r=0.6,\ \lambda=0.6\quad\Rightarrow\quad k_{\min}=3$};
  \node[anchor=east] at (367,102) {Keep if $a_j\ge k_{\min}$ and $|p_j-q_j|\ge k_{\min}$};
  \node[anchor=west,font=\fontsize{8.5}{10}\selectfont\bfseries] at (0,78) {Coordinate};
  \node[font=\fontsize{8.5}{10}\selectfont\bfseries] at (145,78) {Updates after SD gate};
  \node at (243,78) {$a_j$};
  \node at (280,78) {$|p_j-q_j|$};
  \node[font=\fontsize{8.5}{10}\selectfont\bfseries] at (337,78) {Result};
  \draw[black!25,line width=.3pt] (0,69) -- (367,69);
  \node[anchor=west,align=left,text width=70pt] at (0,55) {Passes after\\filtering};
  \node[anchor=west,align=left,text width=70pt] at (0,32) {Conflicting\\active signs};
  \node[anchor=west,align=left,text width=70pt] at (0,9) {Too few\\active voters};
  \foreach \xx/\yy/\value in {85/55/1.0,115/55/1.1,145/55/0.9,
    85/32/1.0,115/32/1.1,145/32/0.9,85/9/1.0,115/9/1.1}{
    \draw[draw=sculptpositive,fill=sculptpositive!7,line width=.5pt]
      (\xx-13,\yy-8) rectangle (\xx+13,\yy+8);
    \node at (\xx,\yy) {$\value$};
  }
  \foreach \xx/\value in {175/-1.0,205/-1.1}{
    \draw[draw=sculptnegative,fill=sculptnegative!7,line width=.5pt]
      (\xx-13,24) rectangle (\xx+13,40);
    \node at (\xx,32) {$\value$};
  }
  \foreach \xx/\yy/\value in {175/55/-0.05,205/55/-0.10,
    145/9/-0.05,175/9/-0.05,205/9/-0.10}{
    \draw[black!30,fill=black!3,dashed,line width=.35pt]
      (\xx-13,\yy-8) rectangle (\xx+13,\yy+8);
    \draw[black!35,line width=.35pt] (\xx-11,\yy+6) -- (\xx+11,\yy-6);
    \node at (\xx,\yy) {$\value$};
  }
  \foreach \yy/\active/\margin in {55/3/3,32/5/1,9/2/2}{
    \node at (243,\yy) {$\active$};
    \node at (280,\yy) {$\margin$};
  }
  \node at (337,55) {Keep: $1.0$};
  \node at (337,32) {Drop: $0$};
  \node at (337,9) {Drop: $0$};
\end{tikzpicture}
\endgroup%


\noindent
\begingroup%
\definecolor{sculptCars}{HTML}{0072B2}%
\definecolor{sculptRESISC45}{HTML}{D55E00}%
\definecolor{sculptEuroSAT}{HTML}{009E73}%
\definecolor{sculptGTSRB}{HTML}{9D5595}%
\definecolor{sculptSVHN}{HTML}{444444}%
\begin{tikzpicture}[x=1pt,y=1pt,font=\fontsize{8.5}{10}\selectfont,
  every node/.style={inner sep=0pt,outer sep=0pt}]
\path[use as bounding box] (0,0) rectangle (367,278);
\node[anchor=west] at (0,270) {\textbf{Consensus ratio $r$}\quad ViT-B/32};
\node[anchor=west] at (0,256) {(a) Forget accuracy $\downarrow$};
\draw[black!12,line width=.25pt] (29,181) -- (172,181);
\draw[black!55,line width=.35pt] (27,181) -- (29,181);
\node[anchor=east] at (24,181) {0};
\draw[black!12,line width=.25pt] (29,202) -- (172,202);
\draw[black!55,line width=.35pt] (27,202) -- (29,202);
\node[anchor=east] at (24,202) {10};
\draw[black!12,line width=.25pt] (29,223) -- (172,223);
\draw[black!55,line width=.35pt] (27,223) -- (29,223);
\node[anchor=east] at (24,223) {20};
\draw[black!12,line width=.25pt] (29,244) -- (172,244);
\draw[black!55,line width=.35pt] (27,244) -- (29,244);
\node[anchor=east] at (24,244) {30};
\draw[black!55,line width=.35pt] (29,181) -- (29,179);
\node[anchor=north] at (29,172) {0.1};
\draw[black!55,line width=.35pt] (60.7778,181) -- (60.7778,179);
\node[anchor=north] at (60.7778,172) {0.3};
\draw[black!55,line width=.35pt] (92.5556,181) -- (92.5556,179);
\node[anchor=north] at (92.5556,172) {0.5};
\draw[black!55,line width=.35pt] (124.333,181) -- (124.333,179);
\node[anchor=north] at (124.333,172) {0.7};
\draw[black!55,line width=.35pt] (156.111,181) -- (156.111,179);
\node[anchor=north] at (156.111,172) {0.9};
\draw[black!55,line width=.35pt] (172,181) -- (172,179);
\node[anchor=north] at (172,172) {1.0};
\draw[black!55,line width=.4pt] (29,244) -- (29,181) -- (172,181);
\node[rotate=90,anchor=center] at (6,212.5) {Accuracy (\%)};
\node[anchor=center] at (100.5,157) {$r$};
\begin{scope}[shift={(13.11111111pt,181.00000000pt)},x=158.88888889pt,y=2.10000000pt]
\draw[sculptCars,line width=.7pt] plot[mark=*,mark size=1.65pt,mark options={line width=.6pt}] coordinates {(0.1,1.1) (0.3,1.2) (0.5,1.3) (0.7,2.7) (0.8,6.8) (0.9,15.6) (1.0,25.3)};
\draw[sculptRESISC45,line width=.7pt] plot[mark=square*,mark size=1.65pt,mark options={line width=.6pt}] coordinates {(0.1,4.8) (0.3,4.8) (0.5,4.8) (0.7,5.5) (0.8,8.4) (0.9,15.0) (1.0,18.8)};
\draw[sculptEuroSAT,line width=.7pt] plot[mark=triangle*,mark size=1.65pt,mark options={line width=.6pt}] coordinates {(0.1,7.4) (0.3,7.4) (0.5,7.2) (0.7,8.3) (0.8,11.9) (0.9,14.4) (1.0,14.4)};
\end{scope}
\node[anchor=west] at (187,256) {(b) ImageNet test retention $\uparrow$};
\draw[black!12,line width=.25pt] (216,181) -- (359,181);
\draw[black!55,line width=.35pt] (214,181) -- (216,181);
\node[anchor=east] at (211,181) {25};
\draw[black!12,line width=.25pt] (216,196.75) -- (359,196.75);
\draw[black!55,line width=.35pt] (214,196.75) -- (216,196.75);
\node[anchor=east] at (211,196.75) {35};
\draw[black!12,line width=.25pt] (216,212.5) -- (359,212.5);
\draw[black!55,line width=.35pt] (214,212.5) -- (216,212.5);
\node[anchor=east] at (211,212.5) {45};
\draw[black!12,line width=.25pt] (216,228.25) -- (359,228.25);
\draw[black!55,line width=.35pt] (214,228.25) -- (216,228.25);
\node[anchor=east] at (211,228.25) {55};
\draw[black!12,line width=.25pt] (216,244) -- (359,244);
\draw[black!55,line width=.35pt] (214,244) -- (216,244);
\node[anchor=east] at (211,244) {65};
\draw[black!55,line width=.35pt] (216,181) -- (216,179);
\node[anchor=north] at (216,172) {0.1};
\draw[black!55,line width=.35pt] (247.778,181) -- (247.778,179);
\node[anchor=north] at (247.778,172) {0.3};
\draw[black!55,line width=.35pt] (279.556,181) -- (279.556,179);
\node[anchor=north] at (279.556,172) {0.5};
\draw[black!55,line width=.35pt] (311.333,181) -- (311.333,179);
\node[anchor=north] at (311.333,172) {0.7};
\draw[black!55,line width=.35pt] (343.111,181) -- (343.111,179);
\node[anchor=north] at (343.111,172) {0.9};
\draw[black!55,line width=.35pt] (359,181) -- (359,179);
\node[anchor=north] at (359,172) {1.0};
\draw[black!55,line width=.4pt] (216,244) -- (216,181) -- (359,181);
\node[rotate=90,anchor=center] at (193,212.5) {Accuracy (\%)};
\node[anchor=center] at (287.5,157) {$r$};
\begin{scope}[shift={(200.11111111pt,141.62500000pt)},x=158.88888889pt,y=1.57500000pt]
\draw[sculptCars,line width=.7pt] plot[mark=*,mark size=1.65pt,mark options={line width=.6pt}] coordinates {(0.1,27.6) (0.3,28.4) (0.5,31.9) (0.7,43.2) (0.8,51.7) (0.9,57.6) (1.0,60.0)};
\draw[sculptRESISC45,line width=.7pt] plot[mark=square*,mark size=1.65pt,mark options={line width=.6pt}] coordinates {(0.1,42.2) (0.3,42.2) (0.5,42.3) (0.7,50.3) (0.8,55.6) (0.9,59.2) (1.0,60.1)};
\draw[sculptEuroSAT,line width=.7pt] plot[mark=triangle*,mark size=1.65pt,mark options={line width=.6pt}] coordinates {(0.1,59.4) (0.3,59.4) (0.5,59.5) (0.7,61.4) (0.8,62.3) (0.9,62.8) (1.0,62.8)};
\end{scope}
\draw[sculptCars,line width=.7pt] plot[mark=*,mark size=1.65pt,mark options={line width=.6pt}] coordinates {(56,144) (64,144)};
\node[anchor=west] at (69,144) {Cars};
\draw[sculptRESISC45,line width=.7pt] plot[mark=square*,mark size=1.65pt,mark options={line width=.6pt}] coordinates {(157,144) (165,144)};
\node[anchor=west] at (170,144) {RESISC45};
\draw[sculptEuroSAT,line width=.7pt] plot[mark=triangle*,mark size=1.65pt,mark options={line width=.6pt}] coordinates {(267,144) (275,144)};
\node[anchor=west] at (280,144) {EuroSAT};
\node[anchor=west] at (0,132) {\textbf{Scaling exponent $\beta$}\quad ViT-B/16};
\node[anchor=west] at (0,118) {(c) Forget accuracy $\downarrow$};
\draw[black!12,line width=.25pt] (29,43) -- (172,43);
\draw[black!55,line width=.35pt] (27,43) -- (29,43);
\node[anchor=east] at (24,43) {4};
\draw[black!12,line width=.25pt] (29,58.75) -- (172,58.75);
\draw[black!55,line width=.35pt] (27,58.75) -- (29,58.75);
\node[anchor=east] at (24,58.75) {6};
\draw[black!12,line width=.25pt] (29,74.5) -- (172,74.5);
\draw[black!55,line width=.35pt] (27,74.5) -- (29,74.5);
\node[anchor=east] at (24,74.5) {8};
\draw[black!12,line width=.25pt] (29,90.25) -- (172,90.25);
\draw[black!55,line width=.35pt] (27,90.25) -- (29,90.25);
\node[anchor=east] at (24,90.25) {10};
\draw[black!12,line width=.25pt] (29,106) -- (172,106);
\draw[black!55,line width=.35pt] (27,106) -- (29,106);
\node[anchor=east] at (24,106) {12};
\draw[black!55,line width=.35pt] (29,43) -- (29,41);
\node[anchor=north] at (29,34) {0.1};
\draw[black!55,line width=.35pt] (60.7778,43) -- (60.7778,41);
\node[anchor=north] at (60.7778,34) {0.3};
\draw[black!55,line width=.35pt] (92.5556,43) -- (92.5556,41);
\node[anchor=north] at (92.5556,34) {0.5};
\draw[black!55,line width=.35pt] (124.333,43) -- (124.333,41);
\node[anchor=north] at (124.333,34) {0.7};
\draw[black!55,line width=.35pt] (156.111,43) -- (156.111,41);
\node[anchor=north] at (156.111,34) {0.9};
\draw[black!55,line width=.35pt] (172,43) -- (172,41);
\node[anchor=north] at (172,34) {1.0};
\draw[black!55,line width=.4pt] (29,106) -- (29,43) -- (172,43);
\node[rotate=90,anchor=center] at (6,74.5) {Accuracy (\%)};
\node[anchor=center] at (100.5,19) {$\beta$};
\begin{scope}[shift={(13.11111111pt,11.50000000pt)},x=158.88888889pt,y=7.87500000pt]
\draw[sculptGTSRB,line width=.7pt] plot[mark=diamond*,mark size=1.65pt,mark options={line width=.6pt}] coordinates {(0.1,7.6) (0.3,7.1) (0.5,6.5) (0.7,5.6) (1.0,4.7)};
\draw[sculptSVHN,line width=.7pt] plot[mark=x,mark size=1.65pt,mark options={line width=.6pt}] coordinates {(0.1,6.8) (0.3,6.9) (0.5,6.9) (0.7,7.1) (1.0,7.5)};
\draw[sculptEuroSAT,line width=.7pt] plot[mark=triangle*,mark size=1.65pt,mark options={line width=.6pt}] coordinates {(0.1,10.9) (0.3,10.3) (0.5,9.7) (0.7,8.7) (1.0,6.8)};
\end{scope}
\node[anchor=west] at (187,118) {(d) ImageNet test retention $\uparrow$};
\draw[black!12,line width=.25pt] (216,43) -- (359,43);
\draw[black!55,line width=.35pt] (214,43) -- (216,43);
\node[anchor=east] at (211,43) {62};
\draw[black!12,line width=.25pt] (216,64) -- (359,64);
\draw[black!55,line width=.35pt] (214,64) -- (216,64);
\node[anchor=east] at (211,64) {64};
\draw[black!12,line width=.25pt] (216,85) -- (359,85);
\draw[black!55,line width=.35pt] (214,85) -- (216,85);
\node[anchor=east] at (211,85) {66};
\draw[black!12,line width=.25pt] (216,106) -- (359,106);
\draw[black!55,line width=.35pt] (214,106) -- (216,106);
\node[anchor=east] at (211,106) {68};
\draw[black!55,line width=.35pt] (216,43) -- (216,41);
\node[anchor=north] at (216,34) {0.1};
\draw[black!55,line width=.35pt] (247.778,43) -- (247.778,41);
\node[anchor=north] at (247.778,34) {0.3};
\draw[black!55,line width=.35pt] (279.556,43) -- (279.556,41);
\node[anchor=north] at (279.556,34) {0.5};
\draw[black!55,line width=.35pt] (311.333,43) -- (311.333,41);
\node[anchor=north] at (311.333,34) {0.7};
\draw[black!55,line width=.35pt] (343.111,43) -- (343.111,41);
\node[anchor=north] at (343.111,34) {0.9};
\draw[black!55,line width=.35pt] (359,43) -- (359,41);
\node[anchor=north] at (359,34) {1.0};
\draw[black!55,line width=.4pt] (216,106) -- (216,43) -- (359,43);
\node[rotate=90,anchor=center] at (193,74.5) {Accuracy (\%)};
\node[anchor=center] at (287.5,19) {$\beta$};
\begin{scope}[shift={(200.11111111pt,-608.00000000pt)},x=158.88888889pt,y=10.50000000pt]
\draw[sculptGTSRB,line width=.7pt] plot[mark=diamond*,mark size=1.65pt,mark options={line width=.6pt}] coordinates {(0.1,64.7) (0.3,64.4) (0.5,64.1) (0.7,63.6) (1.0,62.7)};
\draw[sculptSVHN,line width=.7pt] plot[mark=x,mark size=1.65pt,mark options={line width=.6pt}] coordinates {(0.1,63.9) (0.3,64.4) (0.5,64.8) (0.7,65.1) (1.0,65.4)};
\draw[sculptEuroSAT,line width=.7pt] plot[mark=triangle*,mark size=1.65pt,mark options={line width=.6pt}] coordinates {(0.1,67.2) (0.3,66.9) (0.5,66.6) (0.7,66.2) (1.0,64.8)};
\end{scope}
\draw[sculptGTSRB,line width=.7pt] plot[mark=diamond*,mark size=1.65pt,mark options={line width=.6pt}] coordinates {(56,6) (64,6)};
\node[anchor=west] at (69,6) {GTSRB};
\draw[sculptSVHN,line width=.7pt] plot[mark=x,mark size=1.65pt,mark options={line width=.6pt}] coordinates {(157,6) (165,6)};
\node[anchor=west] at (170,6) {SVHN};
\draw[sculptEuroSAT,line width=.7pt] plot[mark=triangle*,mark size=1.65pt,mark options={line width=.6pt}] coordinates {(267,6) (275,6)};
\node[anchor=west] at (280,6) {EuroSAT};
\end{tikzpicture}
\endgroup%